\documentclass[11pt]{article}

\usepackage[preprint]{acl}

\usepackage{times}
\usepackage{latexsym}

\usepackage[T1]{fontenc}

\usepackage[utf8]{inputenc}

\usepackage{microtype}

\usepackage{inconsolata}

\usepackage{graphicx}

\usepackage{bigstrut}

\usepackage{tikz}
\usepackage{pgfplots}
\pgfplotsset{compat=1.18}
\usetikzlibrary{
math,
calc,
positioning,
intersections,
fit,
matrix,
datavisualization,
patterns.meta,
decorations.pathreplacing,
decorations.markings,
arrows.meta,
shapes.geometric,
pgfplots.groupplots,
shapes.misc,
shadows.blur,
patterns,
arrows.meta,
}
\usepgfplotslibrary{fillbetween}
\tikzset{>=latex}
\pgfdeclarelayer{background}
\pgfsetlayers{background, main}

\usepackage[ruled,noend,linesnumbered]{algorithm2e}
\usepackage{devanagari}
\usepackage{twemojis}

\newcommand{\tokPakistani}{{\dn pAEk-tAnF}} %
\newcommand{\tokRakhlo}{{\dn rKlo}}         %
\newcommand{\tokKe}{{\dn k\?}}              %
\newcommand{\tokBaad}{{\dn bAd}}             %
\newcommand{\tokKaam}{{\dn kAm}}             %
\newcommand{\tokAayega}{{\dn aAy\?gA}}       %

\usepackage[dvipsnames]{xcolor}
\usepackage{tcolorbox}
\usepackage{amsmath}
\usepackage{stmaryrd}
\usepackage{amsthm}
\usepackage{bm}
\usepackage{amssymb}
\usepackage{mathtools}
\usepackage{booktabs, makecell, colortbl, multirow, subcaption}
\newcolumntype{a}{>{\columncolor{Gray!10}}l}
\newcolumntype{b}{>{\columncolor{Gray!20}}l}

\DontPrintSemicolon
\makeatletter
\renewcommand{\algocf@Vsline}[1]{%
  \strut\par\nointerlineskip%
  \algocf@bblockcode%
  \algocf@push{\skiprule}%
  \hbox{\textcolor{gray!50!white}{\vrule}%
    \vtop{\algocf@push{\skiptext}%
      \vtop{\algocf@addskiptotal #1}}}%
  \algocf@pop{\skiprule}%
  \algocf@eblockcode%
}
\makeatother

\SetCommentSty{mycommfont}

\def\eqref#1{equation~\ref{#1}}

\def\1{\bm{1}}

\def\vc{{\bm{c}}}
\def\vd{{\bm{d}}}

\def\vf{{\bm{f}}}

\def\vh{{\bm{h}}}

\def\vp{{\bm{p}}}
\def\vq{{\bm{q}}}

\def\vt{{\bm{t}}}

\def\vw{{\bm{w}}}
\def\vx{{\bm{x}}}
\def\vy{{\bm{y}}}

\def\evc{{c}}
\def\evd{{d}}

\def\evf{{f}}

\def\evp{{p}}

\def\mC{{\bm{C}}}
\def\mD{{\bm{D}}}
\def\mE{{\bm{E}}}

\def\mH{{\bm{H}}}

\def\mW{{\bm{W}}}

\def\mY{{\bm{Y}}}

\DeclareMathAlphabet{\mathsfit}{\encodingdefault}{\sfdefault}{m}{sl}
\SetMathAlphabet{\mathsfit}{bold}{\encodingdefault}{\sfdefault}{bx}{n}

\newcommand{\R}{\mathbb{R}}

\newcommand{\softmax}{\mathrm{softmax}}

\newcommand{\KL}{D_{\mathrm{KL}}}

\DeclareMathOperator*{\argmax}{arg\,max}

\def\vpi{{\mathbf{\pi}}}

\newcommand\blfootnote[1]{%
  \begingroup
  \renewcommand\thefootnote{}\footnote{#1}%
  \addtocounter{footnote}{-1}%
  \endgroup
}

\title{Who Killed the Refinement Model?\\
Revisiting the Transformer-based Architecture for Sequence Labeling}

\author{%
    Ayoub Hammal\textsuperscript{1} \qquad Pierre Zweigenbaum\textsuperscript{1} \qquad Caio Corro\textsuperscript{2} 
\\
\textsuperscript{1}Université Paris-Saclay, CNRS, LISN
\\
\textsuperscript{2}Université de Rennes, INSA Rennes, CNRS, IRISA
\\
\texttt{\{ayoub.hammal,pz\}@lisn.fr} \qquad\texttt{caio.corro@irisa.fr}
}

\begin{document}
\maketitle
\begin{abstract}
We revisit iterative refinement for sequence labeling, where a model progressively revises its predictions.
Our architecture conditions self-attention on embedded intermediate predictions (\emph{drift states}), without directly adding them to the residual bypass.
Such architectures suffer from a training-test mismatch where intermediate self-attention layers tend to overfit during training, leading to to a severe covariate shift at inference time.
We identify this as a vertical exposure bias and address it by relaxing the intermediate supervision and skewing the training-time intermediate predictions toward plausible errors.
Across joint segmentation and part-of-speech (POS) tagging, POS tagging and named-entity recognition in multiple languages, our refinement model consistently outperforms strong single-pass baselines even on early layers.
We also provide a proof of concept of its pre-training and transfer learning capabilities through supervised POS-to-NER transfer.
\end{abstract}

\section{Introduction}

\definecolor{correct}{RGB}{30,130,60}
\definecolor{incorrect}{RGB}{190,45,45}

\begin{figure*}[t]
\centering

\begin{tikzpicture}

\matrix (m) [
    matrix of nodes,
    nodes={
        anchor=center,
        font=\scriptsize,
        inner xsep=2pt,
        inner ysep=2.5pt
    },
    column sep=4pt,
    row sep=2pt
] {

\textbf{Dear} &
\tokPakistani &
\textbf{fans} &
\tokRakhlo &
\textbf{match} &
\tokKe &
\tokBaad &
\tokKaam &
\tokAayega &
\texttwemoji{joy}\texttwemoji{joy} &
\textbf{\#IndvsPak}
\\

\textcolor{correct}{JJ} &
\textcolor{incorrect}{N\_NN} &
\textcolor{correct}{N\_NN} &
\textcolor{correct}{N\_NN} &
\textcolor{correct}{N\_NN} &
\textcolor{correct}{PR\_PRQ} &
\textcolor{correct}{N\_NN} &
\textcolor{incorrect}{N\_NN} &
\textcolor{correct}{N\_NNP} &
\textcolor{correct}{RD\_PUNC} &
\textcolor{correct}{\#}
\\

\textcolor{correct}{JJ} &
\textcolor{correct}{N\_NNP} &
\textcolor{correct}{N\_NN} &
\textcolor{correct}{N\_NN} &
\textcolor{correct}{N\_NN} &
\textcolor{correct}{PR\_PRQ} &
\textcolor{incorrect}{N\_NST} &
\textcolor{incorrect}{N\_NN} &
\textcolor{incorrect}{N\_NN} &
\textcolor{correct}{RD\_PUNC} &
\textcolor{correct}{\#}
\\

\textcolor{correct}{JJ} &
\textcolor{correct}{N\_NNP} &
\textcolor{correct}{N\_NN} &
\textcolor{correct}{N\_NN} &
\textcolor{correct}{N\_NN} &
\textcolor{correct}{PR\_PRQ} &
\textcolor{correct}{N\_NN} &
\textcolor{correct}{RB\_ALC} &
\textcolor{incorrect}{N\_NN} &
\textcolor{correct}{RD\_PUNC} &
\textcolor{correct}{\#}
\\

\textcolor{correct}{JJ} &
\textcolor{correct}{N\_NNP} &
\textcolor{correct}{N\_NN} &
\textcolor{correct}{N\_NN} &
\textcolor{correct}{N\_NN} &
\textcolor{correct}{PR\_PRQ} &
\textcolor{correct}{N\_NN} &
\textcolor{correct}{RB\_ALC} &
\textcolor{correct}{N\_NNP} &
\textcolor{correct}{RD\_PUNC} &
\textcolor{correct}{\#}
\\
};

\node[left=6mm of m-1-1, font=\scriptsize\bfseries] {Tokens};
\node[left=6mm of m-2-1, font=\scriptsize] {$\widehat{Y}_0$};
\node[left=6mm of m-3-1, font=\scriptsize] {$\widehat{Y}_1$};
\node[left=6mm of m-4-1, font=\scriptsize] {$\widehat{Y}_2$};
\node[left=6mm of m-5-1, font=\scriptsize] {$\widehat{Y}_3$};

\draw[gray!50]
    ([yshift=-2pt]m-1-1.south west)
    --
    ([yshift=-2pt]m-1-11.south east);

\draw[->, thick, gray!70]
    ([xshift=-4mm]m-2-1.west)
    --
    ([xshift=-4mm]m-5-1.west);

\end{tikzpicture}

\caption{
Example of intermediate predictions of our iterative refinement strategy for part-of-speech tagging on the ICON dataset.
Green tags match the gold annotation and red tags are incorrect.
The forth layer converges to the gold sequence.
}
\label{fig:layer-refinement}

\end{figure*}

\blfootnote{The title is a reference to \citet{domke2008dm}, who had also proposed revisiting ``supposedly outdated'' techniques that had been overlooked in the literature.}

Sequence labeling is a fundamental structured prediction task that assigns one tag to each element of an input sequence \cite{smith:2011:synthesis}.
Applications include word segmentation \cite{xue-2003-chinese}, part-of-speech (POS) tagging \cite{church-1988-stochastic}, named-entity recognition \cite[NER,][]{tjong-kim-sang-2002-conll,tjong-kim-sang-de-meulder-2003-conll}, chunking \cite{ramshaw-marcus-1995-text,tjong-kim-sang-veenstra-1999-representing} and parsing \cite{xipeng-2009,marcheggiani-etal-2017-simple,gomez2018sequencelabeling,amini-etal-2023-hexatagging}.
The standard framework for sequence labeling is based on a two-step pipeline:
(1) a parametrized scoring function that takes as input a sequence and returns corresponding scores (\emph{e.g.}, a score for each tag at each input position)
and (2) a prediction function that takes as input scoring information and predicts the corresponding best sequence of tags (\emph{e.g.}, the tag of maximum weight at each position).

Over the years, the literature has mainly followed the machine learning development for the scoring function,
starting with linear models \cite{collins-2002-discriminative}, then convolutional \cite{collobert2011fromscratch} and LSTM networks \cite{hochreiter1997lstm,lample2016neuralarchitectureforner,ma2016endtoendseqlab} and finally self-attentive encoders \cite{vaswani2017transformers,tsai-etal-2019-small}.
For the prediction function, previous work proposed conditional random fields \cite{lafferty2001crf} with different factor decompositions \cite{ye2009highorder,vieira-etal-2016-speed,lavergne-yvon-2017-learning} and constraints \cite{kanthak2004fsa,tromble-eisner-2006-fast,corro2024discner},
novel (approximate) decoding algorithms \cite{maleki2014rankconvergence,wang2020meanfield,hassan2021parallel,sarkka2023parallel}
and even different distribution families \cite{niculae2018sparsemap,corro-etal-2025-bregman}.

In the end,
the modern \emph{de facto} standard for sequence labeling
simply relies on a transformer encoder for the scoring function
followed by a decomposable prediction function that selects the tag of maximum weight at each position.
This architecture obtains state-of-the-art results while enabling temporal parallelization on GPUs for both training and inference.
In this work,
we aim to study whether the iterative refinement strategy that has been proposed for more complicated structured prediction problems \cite{lyu-etal-2019-semantic,lee-etal-2018-deterministic,10.1162/tacl_a_00358}
can be applied to sequence labeling \emph{while keeping the model as close as possible to this standard one}.

In the refinement strategy, the model iteratively revises its predictions using intermediate hypotheses to guide subsequent computations, see Figure~\ref{fig:layer-refinement}.
In our layer-wise setting, a key challenge is the mismatch between the intermediate predictions encountered during training and those encountered at inference.
In a standard refinement setup, each layer produces an intermediate tag distribution that is sampled during training to condition the next layer.
Because transformer encoders easily overfit on training data, these intermediate distributions are far more accurate during training than at test time.
Consequently, deeper layers are trained on artificially clean histories and experience a severe covariate shift when confronted with noisier predictions during inference.

Our contributions can be summarized as follows:
\textbf{(1)} We propose a transformer encoder architecture that injects embedded intermediate predictions (\emph{drift states});
\textbf{(2)} We identify a vertical exposure bias in layer-wise refinement models, where overfitting at intermediate layers creates a covariate shift that undermines deeper layers at inference.
\textbf{(3)} We introduce three complementary training mechanisms to align the training-time drift distribution with test-time errors (gold probability capping, empirical prior injection and layer-dependent loss targets);
\textbf{(4)} We validate our approach on joint segmentation and POS tagging, POS tagging, and NER across multiple languages and dataset sizes, demonstrating consistent improvements over a strong transformer-based baseline;
\textbf{(5)} We further provide a proof of concept of the refinement model's pre-training and transfer learning capabilities through supervised POS-to-NER transfer.
Our code is publicly available.\footnote{\url{https://github.com/ayoubhammal/prediction-refinement}}

\paragraph{Notations.}
We will denote by $\triangle (k)$ the simplex of dimension $k-1$ and we omit the dimension when the context is not ambiguous.
We will use $[k]$ to denote the set of integers $\{1, \dots k\}$.
We use lowercase and uppercase bold letters to denote vectors and matrices, respectively.

\section{Refinement Model}
\label{sec:refinement_model}

In this section, we first describe the standard model used for sequence labeling,
and then propose our adaptation of refinement models for transformer encoders.

Without loss of generality, we assume the input is of length $n$.
We write $X$ the input vocabulary and $T= [k]$ the output tag set.
Let $\vx = (x_1 ... x_n)$ be the input sequence with $x_j \in X, \forall j \in [n]$.
We aim to predict a sequence $\vt = (t_1 ... t_n)$
where $t_j \in T$ is the tag associated with input $x_j$, $\forall j \in [n]$.
As usual, we represent an output $\vt$ using a sufficient statistic matrix $\mY \in \R^{n \times k}$, where $\vy_j, j\in[n]$, is a one-hot vector encoding tag selection for position $j$, and we denote the set of such matrices by $Y$.

\subsection{Sequence Labeling Baseline}

In a standard sequence labeling model,
we first embed the input sequence:
\begin{align*}
    e&: X^n \to \R^{n \times h} & \mH_0 &= e(\vx), \\
\intertext{where each row in matrix $\mH_0$ is an element embedding,
    \emph{i.e.} $\vh_{0, j} \in \R^h$ is the embedding of $x_j$ (see Appendix~\ref{app:training_hyperparam} for implementation details).
Then, a sequence of attention layers computes context-sensitive representations of the input sequence:}
    f_1&: \R^{n\times h} \to \R^{n \times h} & \mH_1 &= f_1(\mH_0), \\
    \vdots \\
    f_l&: \R^{n\times h} \to \R^{n \times h} & \mH_l & = f_l(\mH_{l-1}), \\
\intertext{where $\vh_{i, j} \in \R^h$ is the context-sensitive embedding of $x_j, j \in [n]$, at layer $i \in [l]$.
Finally, a scoring layer takes as input $\mH_l$ and computes tag scores for each position:}
    s^\text{(out)}&: \R^{n\times h} \to \R^{n \times k} & \mW & = s^\text{(out)}(\mH_{l}).
\end{align*}
In the output matrix $\mW$, element $w_{j, t}$ is the score (or logit) associated with assigning tag $t \in T$ to word $x_j, j \in [n]$.

The prediction function simply selects the tag of maximum weight for each input element, that is the sufficient statistics $\widehat{\mY} \in Y$ of the predicted tag sequence is:
\begin{align*}
    \widehat{\mY} &= \argmax_{\mY \in Y}~\langle \mY, \mW\rangle,\\
\intertext{that reduces to separable position-wise problems:}
    \widehat{\vy}_j &= \argmax_{\vp \in \triangle(k)} ~\langle \vp, \vw_j\rangle.
\end{align*}
Given the expected (gold) sufficient statistics $\mY^* \in Y$, we train the model using a decomposable loss:
\begin{align*}
    \ell^{\text{(seq)}}\!: \R^{n \times k} \times \operatorname{conv}(Y) &\to \R_{\geq 0} \\
    \ell^{\text{(seq)}}(\mW ; \mY^{*}) &= \sum_{j \in [n]} \ell^{\text{(nll)}}(\vw_j ; \vy_j^{*}),
\end{align*}
where $\ell^{\text{(nll)}}$ is the multi-class classification negative log-likelihood loss:
\begin{align*}
    \ell^{\text{(nll)}}\!: \R^{k} \times \triangle(k) &\to \R_{\geq 0} \\
    \ell^{\text{(nll)}}(\vw ; \vy) &= - \langle \vw, \vy \rangle + \log \sum_{t \in T} \exp w_{t}.
\end{align*}

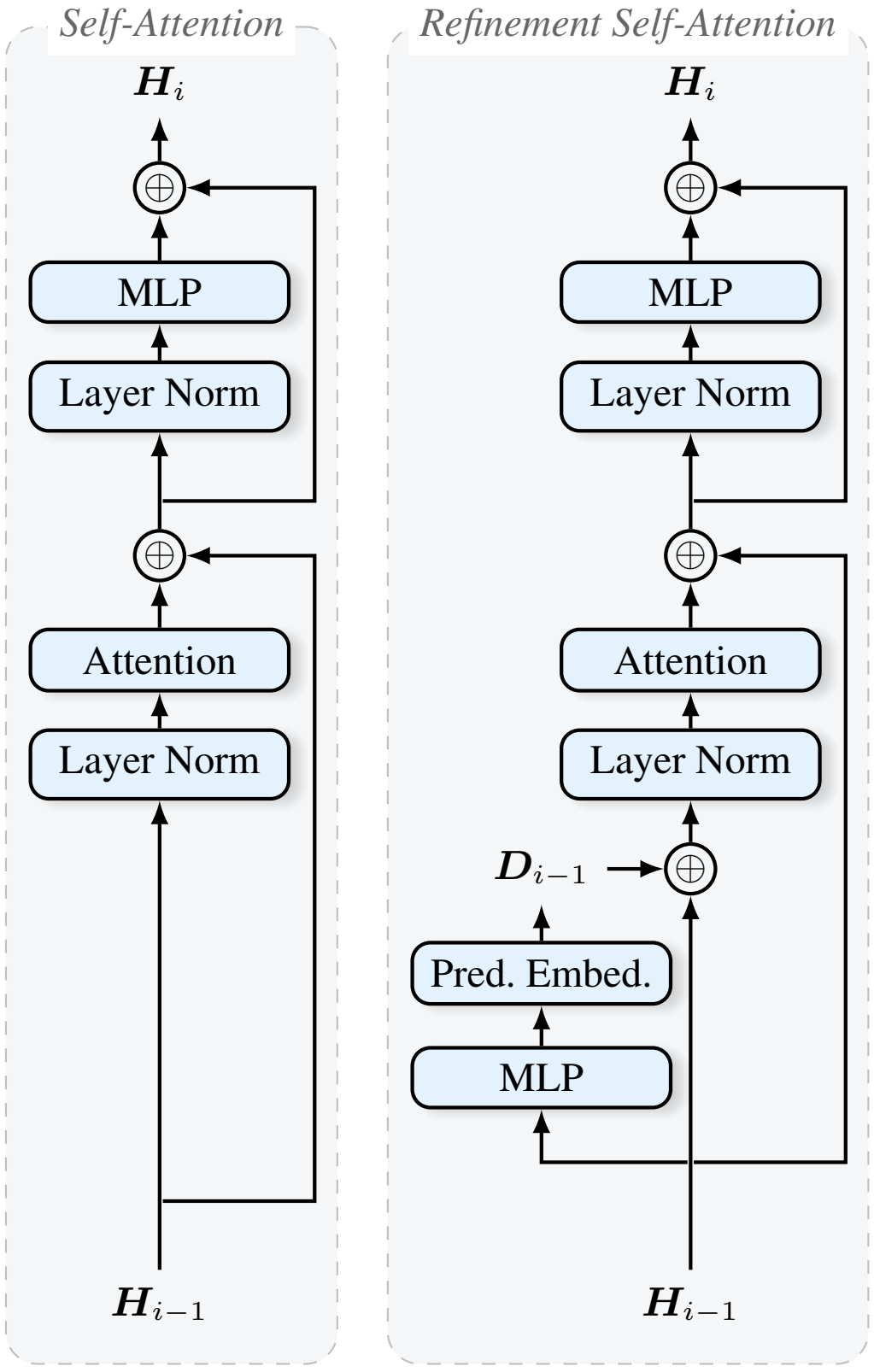
\begin{figure}[t]
   \centering
   \begin{tikzpicture}[
    font=\small,
    node distance=2.1em and 1em,
    op/.style={rectangle, draw, thick, minimum width=2cm, align=center, rounded corners=4pt, line width=.8pt,
        blur shadow={shadow blur steps=8, shadow opacity=15, shadow yshift=-1pt, fill=attc}
    },
    sum/.style={circle, draw, thick, minimum size=1.0em, align=center, inner sep=0pt},
]

\definecolor{framec}{HTML}{F4F6F8}
\definecolor{attc}  {HTML}{E3F2FD}

\node (dinput) {$\mH_{i-1}$};
\node[     above=of dinput, inner sep=0pt] (dbif1) {};

\node[op,  above=1em of dbif1, xshift=-3.0em] (diph) {MLP};
\node[op,  above of= diph] (dipe) {Pred.\ Embed.};
\node[     above of=dipe] (ddrift) {$\mD_{i-1}$};

\node[sum] at (ddrift -| dbif1) (djoin0) {$\oplus$};
\node[op,  above of=djoin0] (dln1) {Layer Norm};
\node[op,  above of=dln1] (dsa) {Attention};
\node[sum, above of=dsa] (djoin1) {$\oplus$};
\node[     above=0.5em of djoin1, inner sep=0pt] (dbif2) {};
\node[op,  above of=dbif2] (dln2) {Layer Norm};
\node[op,  above of=dln2] (dmlp) {MLP};
\node[sum, above of=dmlp] (djoin2) {$\oplus$};
\node[     above of=djoin2] (doutput) {$\mH_{i}$};

\draw[->, thick] (dinput) -- (djoin0);
\draw[->, thick] (djoin0) -- (dln1);
\draw[->, thick] (dln1) -- (dsa);
\draw[->, thick] (dsa) -- (djoin1);
\draw[->, thick] (djoin1) -- (dln2);
\draw[->, thick] (dln2) -- (dmlp);
\draw[->, thick] (dmlp) -- (djoin2);
\draw[->, thick] (djoin2) -- (doutput);
\draw[->, thick] (ddrift) -- (djoin0);
\draw[->, thick] (dbif1) -- ++(1.2,0) |- (djoin1);
\draw[->, thick] (dbif2) -- ++(1.2,0) |- (djoin2);
\draw[->, thick] (dbif1) -| (diph);
\draw[->, thick] (diph) -- (dipe);
\draw[->, thick] (dipe) -- (ddrift);

\node[left=8.0em of dinput] (input) {$\mH_{i-1}$};
\node[above of=input, inner sep=0pt] (bif1) {};

\node[op] at (dln1 -| input) (ln1) {Layer Norm};
\node[op, above of=ln1] (sa) {Attention};
\node[sum, above of=sa] (join1) {$\oplus$};
\node[above=0.5em of join1, inner sep=0pt] (bif2) {};
\node[op, above of=bif2] (ln2) {Layer Norm};
\node[op, above of=ln2] (mlp) {MLP};
\node[sum, above of=mlp] (join2) {$\oplus$};
\node[above of=join2] (output) {$\mH_{i}$};

\draw[->, thick] (input) -- (ln1);
\draw[->, thick] (ln1) -- (sa);
\draw[->, thick] (sa) -- (join1);
\draw[->, thick] (join1) -- (ln2);
\draw[->, thick] (ln2) -- (mlp);
\draw[->, thick] (mlp) -- (join2);
\draw[->, thick] (join2) -- (output);
\draw[->, thick] (bif1) -- ++(1.2,0) |- (join1);
\draw[->, thick] (bif2) -- ++(1.2,0) |- (join2);

\coordinate (c) at ($(bif1)+(1.2,0)$);
\coordinate (dc) at ($(dbif1)+(1.2,0)$);

\begin{scope}[on background layer]
    \node[fit=(input)(output)(mlp)(ln1)(sa)(c), inner sep=5pt, draw=gray!50, dashed,
          rounded corners=7pt, fill=framec] (enc) {};
\end{scope}
\node[fill=white, inner sep=2.5pt, font=\footnotesize\itshape,
      text=gray!80!black] at (enc.north) {Self-Attention};
      
\begin{scope}[on background layer]
    \node[fit=(dinput)(doutput)(dmlp)(dln1)(dsa)(dc)(diph)(dipe)(ddrift), inner sep=5pt, draw=gray!50, dashed,
          rounded corners=7pt, fill=framec] (denc) {};
\end{scope}
\node[fill=white, inner sep=2.5pt, font=\footnotesize\itshape,
      text=gray!80!black] at (denc.north) {Refinement Self-Attention};
\end{tikzpicture}
   \caption{\textbf{(Left)} Standard self-attention layer. \textbf{(Right)} Modified self-attention layer with injected drift state $\mD_{i-1} = \widehat{\mY}_{i-1} \mE_{i-1}$.}
   \label{fig:self_attention_archis}
\end{figure}

\paragraph{Attention layer.}
We recall that each attention layer $i \in [l]$ in a transformer encoder is composed of a self-attentive function $f_i^{\text{(att)}}: \R^{n \times h} \to \R^{n \times h}$ followed by a multi-layer perceptron $f^{\text{(mlp)}}_i: \R^{n \times h} \to \R^{n \times h}$ as follows:\footnote{To simplify notations, we ignore layer norm functions.}
\begin{align}
    f_i(\mH_{i-1}) &= f^{\text{(att)}}_i(\mH_{i-1}) + \mH_{i-1} \nonumber \\
                    &\phantom{=} + f^{\text{(mlp)}}_i\big(f^{\text{(att)}}_i(\mH_{i-1}) + \mH_{i-1}\big), \label{eq:selfatt}
\end{align}
where term repetitions are due to residual connections.
An illustration is given in Figure~\ref{fig:self_attention_archis}.

\subsection{Refinement Model}

At the heart of refinement models lies a simple idea: rather than committing to a single final prediction, the model iteratively refines its hypothesis about the predicted tag sequence.
In previous work, the same network (with the same parameters) was used for each refinement step \cite{lyu-etal-2019-semantic,10.1162/tacl_a_00358}.
We instead propose to \emph{directly modify the transformer encoder architecture to incorporate intermediate refinement steps}.

A natural way to implement this is to equip every transformer encoder layer with an auxiliary prediction head, predict an intermediate tag sequence  from its distribution, embed it back into the hidden dimension, and feed it as additional input to the next layer.
However, this naive design suffers from a critical flaw:
because intermediate tag embeddings are injected at every layer, residual connections lead to accumulation of information from tag embeddings.
To prevent this, we introduce a dedicated bypass mechanism that injects the embedded prediction, which we call a \emph{drift state}, alongside the residual branch rather than inside it.

In this setting, each self-attention layer is modified as follows.
Let layer $i \in [l]$ receives input $\mH_{i-1}$.
Similarly to the output layer,
a multilayer perceptron $s^\text{(ref)}_{i-1}$ is used to compute tag weights and then predict the best sequence of tags at this layer:
\begin{align*}
    s^\text{(ref)}_{i-1}&: \R^{n\times h} \to \R^{n \times k} & \mW_{i-1} = s^{\text{(ref)}}_{i-1}(\mH_{i-1}),
\end{align*}
and the sufficient statistics $\widehat{\mY}_{i-1}$ of the intermediate prediction are defined as:
\begin{align}
    \label{eq:intermediate_argmax}
    \widehat{\mY}_{i-1} &= \argmax_{\mY \in Y}~\langle \mY, \mW_{i-1} \rangle.
\end{align}
Using an embedding table $\mE_{i-1} \in \R^{k \times h}$,
we can write $\widehat{\mY}_{i-1} \mE_{i-1}$ for the embedded intermediate projection.
Finally, the overall refinement attention layer is constructed as follows:
\begin{align}
    \mD_{i-1} &= \widehat{\mY}_{i-1} \mE_{i-1} \in \R^{n \times h},
    \nonumber \\
    f_i(\mH_{i-1}) &= f^{\text{(att)}}_i(\mH_{i-1} + \mD_{i-1}) + \mH_{i-1}
    \label{eq:refatt} \\
    &\hspace{-10pt} + f^{\text{(mlp)}}_i\big(f^{\text{(att)}}_i(\mH_{i-1} + \mD_{i-1}) + \mH_{i-1} \big), \nonumber
\end{align}
where we call $\mD_{i-1}$ the drift state.

In this construction, the embedded intermediate predictions modify only the input to self-attention, while the residual connection continues to ``carry'' $\mH_{i-1}$.
Self-attention can therefore combine input representations with neighboring tag predictions when computing its update, without directly adding the newly injected tag embeddings to the residual bypass.
An illustration is given in Figure~\ref{fig:self_attention_archis}.

\paragraph{Training signal.}
In the basic refinement model,
each intermediate prediction layer is trained with the same supervised loss as the output,
that is for each intermediate layer $i \in [l]$ we add a loss term $\ell^\text{(seq)}(\mW_{i-1} ; \mY^*)$.

In practice, however, we observe two important issues with this basic training methodology.
First, there is a mismatch between intermediate layer errors seen during training,
and actual intermediate prediction errors on unseen data.
Second, the intermediate layers tend to overfit quickly during training, leading to poor exploration on unseen data.
We develop tailored training strategies to bypass these limitations in Sections~\ref{sec:latent_predictions} and~\ref{sec:training_objective}, respectively.

\section{Learning Robust Refinement Steps}
\label{sec:latent_predictions}

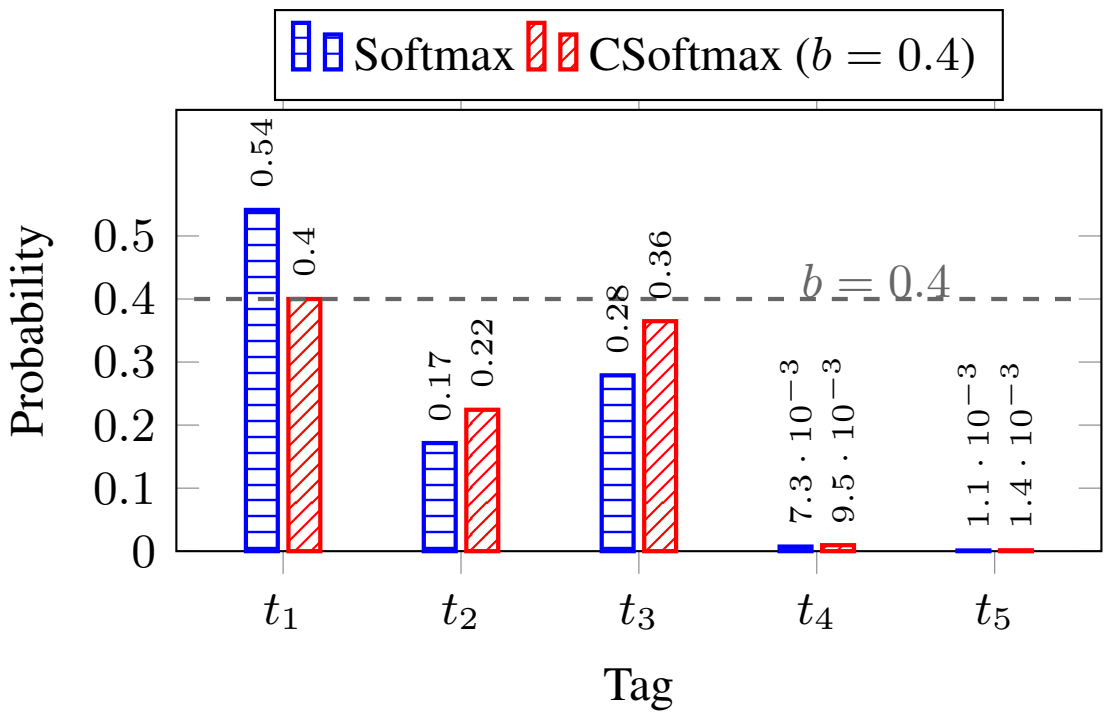
\begin{figure}[t]
    \centering
        \begin{tikzpicture}
\begin{axis}[
    small,
    ybar,
    axis background/.style={fill=white},
    width=\linewidth,
    height=4.5cm,
    bar width=6pt,
    ymin=0, ymax=0.70,
    ytick={0,0.1,0.2,0.3,0.4,0.5},
    xtick={1,2,3,4,5},
    xticklabels={$t_1$,$t_2$,$t_3$,$t_4$,$t_5$},
    xlabel={Tag},
    ylabel={Probability},
    legend style={font=\small, at={(0.5, 1.02)},anchor=south,legend columns=-1},
    enlarge x limits=0.15,
    nodes near coords,
    every node near coord/.append style={font=\tiny, rotate=90, anchor=west},
    clip=false,
]

\addplot[fill=blue!35!white, draw=blue, thick, pattern=horizontal lines, pattern color=blue] coordinates {
    (1, 0.5413)
    (2, 0.1715)
    (3, 0.2789)
    (4, 0.0073)
    (5, 0.0011)
};
\addlegendentry{Softmax}

\addplot[fill=red!35!white, draw=red, thick, pattern=north east lines, pattern color=red] coordinates {
    (1, 0.4000)
    (2, 0.2243)
    (3, 0.3648)
    (4, 0.0095)
    (5, 0.0014)
};
\addlegendentry{CSoftmax ($b=0.4$)}

\draw[dashed, thick, black!60] (axis cs:0.5,0.4) -- (axis cs:5.5,0.4);
\node[anchor=west, font=\small, black!60] at (axis cs:3.8,0.43) {$b=0.4$};

\end{axis}
\end{tikzpicture}
    \caption{Effect of the constrained softmax with a gold-probability cap $b=0.4$ on tag $t_1$. Excess mass from the dominant class is redistributed proportionally over the remaining classes.}
    \label{fig:csoftmax}
\end{figure}

In preliminary experiments, we observed that intermediate-layer error rates were considerably higher at inference time than during training.
Consequently, later layers encounter noisier tag sequences, creating a \emph{covariate shift} in their conditioning variables \cite{shimodaira2000covariate,bickel2009covariate}.\footnote{This mismatch is analogous to exposure bias \citep{ranzato2016sequenceleveltrainingrecurrent} in autoregressive generation, where teacher forcing conditions the model on gold histories during training but on its own predictions at inference.}
We explore three complementary ways to make intermediate predictions more robust to this covariate shift.

\paragraph{Sampling.}
During the forward pass in the encoder, we select the best tag sequence at each refinement layer, see Equation~\ref{eq:intermediate_argmax}.
Following \citet{lyu-etal-2019-semantic}, during training we can instead sample tags from a softmax distribution.

Note that the softmax function can be expressed as a regularized argmax function \cite{blondel2020fy}, that is for any vector $\vw \in \R^k$:
\begin{align} \label{eq:softmax}
    \mathrm{softmax}(\vw)
    =
    \argmax_{\vp \in \triangle(k)}~
    \langle \vp, \vw \rangle + H[\vp],
\end{align}
where $H[\vp] = -\langle \vp, \log \vp \rangle$ is the Shannon entropy.
This shows that both regimes can be interpreted as sampling from a distribution,
where in Equation~\ref{eq:intermediate_argmax} the distribution puts all the mass on the tag of maximum weight,
whereas in Equation~\ref{eq:softmax} the distribution is ``flattened'' using Entropy regularization.

\paragraph{Prior constraints.}
To introduce knowledge about covariate shift,
we can introduce a prior distribution $\vq \in \triangle(k)$ that aims to skew the distribution of a tag toward a more realistic distribution.
Let $H[\cdot,\cdot]$ be the cross-entropy \citep[Sec.~4.3.4]{bishop} defined as:
\begin{align*}
    H&: \triangle(k) \times \triangle(k) \to \R & H[\vp,\vq] = -\langle \vp,\log \vq \rangle.
\end{align*}
Using this, we can constrain the distribution to be ``close'' to the prior by adding a constrained to the variational formulation of the softmax:
\begin{align}
    \argmax_{\vp \in \triangle(k)}~ \langle \vp, \vw \rangle + H[\vp]
    ~~\text{s.t.}~~
    H[\vp,\vq] \leq \lambda, \label{eq:softmax-w-prior}
\end{align}
with $\lambda \geq 0$, which is similar to the f-divergence operator introduced by  \citet{roulet2025lossfunctionsoperatorsgenerated}.

\paragraph{Constrained gold class.}
In practice, the model quickly overfits on the training data, meaning that the gold class has a very high probability of being sampled.
Therefore, we also propose to cap the probability of the gold tag $t^*$ at a predefined maximum $b \in [0,1]$ \citep{martins2017learningeasy}.
In this setting, the constrained softmax formulation is:
\begin{align}
    \argmax_{\vp \in \triangle(k)}~ \langle \vp,\vw \rangle + H[\vp] 
    ~~\text{s.t.}~~ \evp_{t^*} \leq b. \label{eq:constrained-softmax}
\end{align}
Since the constraints in problems~(\ref{eq:softmax-w-prior}) and (\ref{eq:constrained-softmax}) are orthogonal, they can be jointly applied:
\begin{align}
\label{eq:constrained-softmax-w-prior}
    \argmax_{\vp \in \triangle(k)} ~&\langle \vp,\vw \rangle + H[\vp] \\
    \quad \text{s.t.} ~& H[\vp,\vq] \leq \lambda,\nonumber\\
                    &\evp_{t^*} \leq b. \nonumber
\end{align}

\paragraph{Practical implementation.}

In practice, instead of solving a doubly constrained problem in~(\ref{eq:constrained-softmax-w-prior}), we equivalently relax the cross-entropy constraint and we define a new operator as the optimal solution of this regularized problem as follows:
\begin{align}
&\mathrm{csoftmax}(\vw; \gamma, \vq, t^*, b)  \nonumber \\
&= \argmax_{\vp \in \triangle(k)}~\langle \vp, \vw \rangle + H[\vp] - \gamma H[\vp, \vq]\qquad \label{eq:csoftmax-regularized} \\
&\qquad\quad~~~\text{s.t.}~\evp_{t^*} \leq b, \nonumber
\end{align}
where $\gamma \geq 0$, as tuning the regularization strength $\gamma$ directly is more intuitive.%
\footnote{%
Note that for any given $\gamma \geq 0$, there exist a $\lambda \geq 0$ such that the two problems~(\ref{eq:constrained-softmax-w-prior}) and (\ref{eq:csoftmax-regularized}) have the same optimal solution.
Further details are provided in Appendix~\ref{app:proof_equivalence_constr_reg}.}
Setting $\gamma=0$ removes the prior bias, while $b=1$ removes the gold-probability cap.

The algorithm to compute the solution of problem~(\ref{eq:csoftmax-regularized}) is described in in App.~\ref{app:proof_csoftmax_solution}.
Figure \ref{fig:csoftmax} shows an example of how constrained softmax alters a base softmax categorical distribution.

\paragraph{Priors.}
We use this constrained softmax operator to bias intermediate training distributions and expose subsequent layers to noisier predictions.
For a given layer we propose two prior distributions $\vq$ for this purpose:
\textbf{(i)} The first layer's distribution $\vp^{(0)}_j$, for each position $j \in [n]$ in the sequence;
\textbf{(ii)} The distribution induced by the confusion matrix calculated on the dev set.

Prior (i) propagates errors from the initial predictions to subsequent refinement layers.
These predictions are computed before self-attention and therefore lack sentence-level context.

For prior (ii), we compute a confusion matrix $\mC\in\mathbb{N}^{k\times k}$ for each layer using its predictions on the dev set.
Entry $c_{t^*,t}$ counts instances with gold tag $t^*$ predicted as tag $t$, for $t\in T$.
We define the prior $\vq_{t*} \in \triangle(k)$ associated with gold tag $t^*$ as
\[
   \vq_{t^*, t} =
    \frac{c_{t^*,t}+1}
         {\sum_{t' \in T}c_{t^*,t'}+k},
         \qquad\forall t \in T.
\]
For a given gold tag $t^*$, the confusion-matrix prior biases intermediate sampling distributions toward tags that the model predicts for $t^*$ on the dev set.
Confusion-matrix priors are initialized uniformly and refreshed after each dev evaluation.

\section{Learning Intermediate Predictors}
\label{sec:training_objective}

\begin{figure}[t]
    \centering
        \begin{tikzpicture}
\begin{axis}[
    small,
    width=\linewidth,
    height=3.5cm,
    xmin=-0.2, xmax=8.2,
    ymin=-0.02, ymax=0.55,
    xtick={0,1,2,3,4,5,6,7,8},
    ytick={0.0,0.1,0.2,0.3,0.4,0.5},
    xlabel={Layer $i$},
    ylabel={$\alpha_i$},
    grid=major,
    legend pos=south west,
    legend style={
        at={(0.50,+1.32)},
        anchor=north,
        legend columns=2,
        font=\small
    },
    axis background/.style={fill=white},
]

\addplot[color=black!60!white, mark=none, thick, solid, domain=0:8, samples=9]
    {0.5*(1-x/8)};
\addlegendentry{Linear}

\addplot[color=red, mark=none, thick, dashed, domain=0:8, samples=9]
    {0.5*((8-x)/8)^0.2};
\addlegendentry{Log (fifth-root)}

\end{axis}
\end{tikzpicture}
    \caption{Comparison of label-smoothing schedules across $l = 8$ refinement layers starting from $\alpha_0 = 0.5$.}
    \label{fig:interpolation_schedules}
\end{figure}
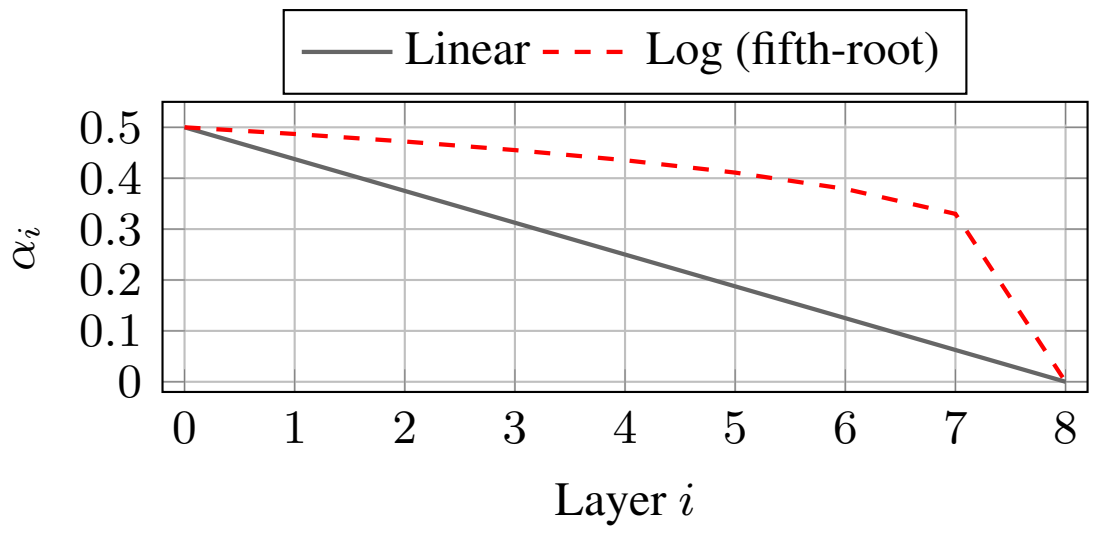

Training all layers against hard gold labels risks wasting the intermediate representations: early layers, which have seen less refinement, should not be penalized as harshly for deviating from gold as the final layer.
Moreover, hard-label cross-entropy encourages increasingly confident predictions on the training data, which can promote overconfidence and overfitting.
Softened targets and confidence penalties have been shown to provide effective regularization \citep{pereyra2017regularizing,muller2019when}.
In our setting, overfitting of intermediate predictions also aggravates the train-test mismatch described in Section~\ref{sec:latent_predictions}, as later layers are conditioned on artificially accurate training predictions.

We therefore define a \emph{layer-specific target distribution} that interpolates between the gold label and a prior distribution, with the interpolation weight scheduled by depth.
This relaxation aims to reduce overfitting in early layers and allows them to explore plausible alternative hypotheses.
Note that these loss priors are distinct from the sampling priors of Section~\ref{sec:latent_predictions}: the former determine the training target, while the latter shape the drift states injected into the next layer during training.

We train each layer using the following interpolation loss for each sequence element:
\begin{align}
& \ell^{(\text{int})} : \R^k \times \triangle(k) \times \triangle(k) \times [0, 1] \to \R_{\geq 0}
\label{eq:interpolation_loss}\\
& \ell^{(\text{int})} (\vw; \vy, \vpi, \alpha)=\ell^{\text{(nll)}}(\vw ; (1 - \alpha) \vy  + \alpha \pi)   \nonumber 
\\
&\quad\quad\quad =(1 - \alpha) \ell^{\text{(nll)}}(\vw ; \vy) + \alpha \ell^{\text{(nll)}}(\vw ; \pi) \nonumber
\end{align}
where $\vy$ is the one-hot encoding of the gold tag, $\vpi \in \triangle(k)$ is a prior distribution, and $\alpha \in [0, 1]$ is the interpolation coefficient.%
\footnote{Note that the intermediate prediction loss or is decoupled from the sampling prior and gold-probability cap that modify the sampling distribution used to construct drift states during training.}

In this work, we experiment with the following prior distributions \citep{yuan2020KDviaLS, sultan-2023-knowledge}:
\textbf{(i)} A uniform prior, corresponding to label smoothing;
\textbf{(ii)} the $\softmax$ distribution induced from the first intermediate prediction layer.\footnote{As the first intermediate predication is used to skew the other intermediate prediction losses, we do not backpropagate gradient through the $\pi$ argument of $\ell^\text{(int)}$ in Eq.~\ref{eq:interpolation_loss}.}
The first-layer prior encourages deeper layers to maintain consistency with the initial prediction unless the refinement signal is strong, discouraging unnecessary departures from plausible initial hypotheses.

\paragraph{Schedule.}
The interpolation coefficient $\alpha_i$ for layer $i$ is scheduled to decrease from an initial value $\alpha_0 > 0$ at layer $0$ to $\alpha_l = 0$ for the last layer $l$.
We compare a linear schedule with a slower-decaying power-law schedule:
\[
    \alpha_i^{\text{(lin)}}
    =\alpha_0^{\text{(lin)}}\frac{l-i}{l},
    \quad
    \alpha_i^{\text{(pow)}}
    =\alpha_0^{\text{(pow)}}\left(\frac{l-i}{l}\right)^{1/5}\hspace{-1.3em}.\hspace{1.3em}
\]
The slower decay keeps intermediate targets relaxed over more of the encoder, with the aim of distributing refinement across depth rather than concentrating it in the earliest layers.
Both schedules reach $\alpha_l=0$, recovering hard gold supervision at the final depth.
Both are illustrated in Figure~\ref{fig:interpolation_schedules}.

\section{Related Work}

\paragraph{Neural architectures.}
Neural architectures for sequence labeling have evolved from linear models \citep{collins-2002-discriminative} to neural architectures, including convolutional networks \citep{collobert2011nlpalmostfromscratch} and BiLSTM \citep{lample2016neuralarchitectureforner,ma2016endtoendseqlab}.
Pre-trained Transformer encoders such as BERT \citep{devlin2019bert} and RoBERTa \citep{liu2019robertarobustlyoptimizedbert} now provide contextual representations for token-level classification.

\paragraph{Refinement models.}
\citet{lyu-etal-2019-semantic}, our closest antecedent, refine dependency-based semantic role labeling by re-encoding inputs at each step, using Gumbel-Softmax noise and weight tying to prevent collapse.
\citet{lee-etal-2018-deterministic} use latent-variable denoising autoencoders for non-autoregressive generation, with recursive shared decoding and fixed token corruption.
We instead condition self-attention on embedded tag predictions (drift states), without direct residual injection, finding non-recursive, layer-specific attention weights outperform sharing.
Unlike their generic noise, we adapt the target-biased generative infusion of \citet{bordes2017learning} to discriminative refinement, aligning per-layer drift sampling with systematic, class-dependent model errors through dev-estimated confusion priors rather than injecting raw targets.

\paragraph{Diffusion models.}
The motivation of refinements steps is similar to the use of denoising steps in diffusion models, that have been recently applied to sequence labeling.
DiffusionSL \citep{huang-etal-2023-diffusionsl, ezquerro-etal-2026-bringing} denoises bit-encoded tag sequences, while DiffusionNER \citep{shen-etal-2023-diffusionner} denoises entity boundaries. \citet{floquet2026approximatestructureddiffusionsequence} combine discrete diffusion with a linear-chain CRF denoiser and parallel mean-field inference.
A downside of these approaches is that they are based on repetitive forward passes in several transformer layers,
leading to extra inference costs.
Our model instead refines an input-conditioned prediction across encoder layers within a single pass, barely modifying the \emph{off-the-shelf} architecture for sequence labeling.
Moreover, during training, we sample intermediate training tags from adjusted prediction heads rather than a prescribed forward corruption process.

\section{Experiments}
\label{sec:experiments}

We experiment in this section with the proposed refinement model on a selection of different sequence labeling tasks.
We compare our model to the standard sequence labeling architecture,
so that results are directly comparable and so we can analyze precisely the impact of our contributions.

\begin{table}[t!]
    \setlength{\tabcolsep}{3pt}
    \setlength{\aboverulesep}{0pt}
    \setlength{\belowrulesep}{0pt}
    \setlength{\cmidrulesep}{0pt}
    \setlength{\cmidrulekern}{0pt}
    \small
    \centering
    \begin{tabular}{@{}cc cc@{}}
        \toprule
        \multicolumn{2}{l}{\textbf{Model}} &
        \makecell{\bigstrut[t]\textbf{Avg.\ dev}\\\textbf{score}} &
        \makecell{\bigstrut[t]\textbf{Avg.\ test}\\\textbf{score}}
        \\
        \midrule
        \multicolumn{2}{@{}l}{\bigstrut[t]\textbf{Baseline}} & $76.1_{\pm 0.26}$ & $70.8_{\pm 0.46}$ \\
        \midrule
        \multicolumn{4}{@{}l@{}}{\bigstrut[t]\textbf{Refinement}} \\
        \bigstrut[t]Tie SA & \bigstrut[t]Tie MLP & \\
        \bigstrut[t]\textcolor{Red}{No}   & \textcolor{Red}{No}   & $75.8_{\pm 0.09}$ & $71.7_{\pm 0.43}$ \\
        \textcolor{Red}{No}   & \textcolor{Green}{Yes} & $\mathbf{76.5_{\pm 0.48}}$ & $72.6_{\pm 0.42}$ \\
        \textcolor{Green}{Yes} & \textcolor{Red}{No}   & $74.5_{\pm 0.24}$ & $70.9_{\pm 0.15}$ \\
        \textcolor{Green}{Yes} & \textcolor{Green}{Yes} & $75.9_{\pm 0.43}$ & $70.8_{\pm 1.14}$ \\
        \bottomrule
    \end{tabular}
    \caption{Ablation on the choice of weight tying: self-attention (SA) layer and multilinear perceptrons that compute intermediate tag prediction weights (MLP).}
    \label{tab:ablation_tying}
\end{table}

\begin{table}[t!]
    \setlength{\tabcolsep}{7pt}
    \setlength{\aboverulesep}{0pt}
    \setlength{\belowrulesep}{0pt}
    \setlength{\cmidrulesep}{0pt}
    \setlength{\cmidrulekern}{0pt}
    \small
    \centering

    \begin{tabular}{@{}l@{\hspace{2.2em}}lal@{}}
        \toprule
        & \textbf{Baseline} & \makecell{\textbf{Refinement}\\default} & \makecell{\textbf{Refinement}\\optimized} \\
        \midrule
        \rowcolor[RGB]{230,230,230} \multicolumn{4}{c}{\bigstrut[t]\textbf{S\&P} (F1 score)} \\
        \midrule
        \bigstrut[t]\textbf{CHN}  & $87.0_{\pm 0.18}$ & $89.0_{\pm 0.28}$ & $\mathbf{88.8_{\pm 0.22}}$ \\ 
        \textbf{JAP}  & $95.3_{\pm 0.12}$ & $96.0_{\pm 0.11}$ & $\mathbf{96.0_{\pm 0.05}}$
        \\[0.2em]
        \textbf{Average} & $91.2$            & $92.5$            & $\mathbf{92.4}$
        \\[0.3em]
        \multicolumn{2}{@{}l@{}}{\bigstrut[t]\textbf{Reduced-data regime}}&&
        \\
        \bigstrut[t]\textbf{CHN}  & $78.5_{\pm 0.49}$ & $82.1_{\pm 0.11}$ & $\mathbf{82.6_{\pm 0.11}}$ \\
        \textbf{JAP}  & $90.2_{\pm 0.13}$ & $91.7_{\pm 0.12}$ & $\mathbf{92.0_{\pm 0.07}}$ \\
        \textbf{Average} & $84.4$            & $86.9$            & $\mathbf{87.3}$            \\
        \midrule
        \rowcolor[RGB]{230,230,230} \multicolumn{4}{c}{\bigstrut[t]\textbf{POS} (Accuracy)} \\
        \midrule
        \bigstrut[t]\textbf{DUT}  & $96.3_{\pm 0.04}$ & $96.2_{\pm 0.24}$ & $\mathbf{96.4_{\pm 0.17}}$ \\
        \textbf{ENG}  & $94.3_{\pm 0.07}$ & $94.6_{\pm 0.10}$ & $\mathbf{94.8_{\pm 0.14}}$ \\
        \textbf{FRA}  & $97.5_{\pm 0.02}$ & $97.6_{\pm 0.05}$ & $\mathbf{97.6_{\pm 0.09}}$ \\
        \textbf{GER}  & $96.4_{\pm 0.05}$ & $96.7_{\pm 0.03}$ & $\mathbf{96.8_{\pm 0.05}}$ \\
        \textbf{GRE}  & $77.3_{\pm 0.51}$ & $79.9_{\pm 0.27}$ & $\mathbf{80.0_{\pm 0.20}}$ \\
        \textbf{SLO}  & $76.3_{\pm 0.70}$ & $79.0_{\pm 0.53}$ & $\mathbf{79.2_{\pm 0.45}}$ \\
        \textbf{VIT}  & $84.0_{\pm 0.26}$ & $85.3_{\pm 0.36}$ & $\mathbf{85.5_{\pm 0.40}}$ \\
        \textbf{LAT}  & $89.1_{\pm 0.21}$ & $89.6_{\pm 0.11}$ & $\mathbf{89.9_{\pm 0.10}}$ \\
        \textbf{ICO}  & $70.8_{\pm 0.46}$ & $73.8_{\pm 0.44}$ & $\mathbf{73.8_{\pm 0.29}}$ \\[0.2em]
        \textbf{Average} & $86.9$            & $88.1$            & $\mathbf{88.2}$            \\[0.3em]
        \multicolumn{2}{@{}l@{}}{\bigstrut[t]\textbf{Reduced-data regime}}&&
        \\
        \bigstrut[t]\textbf{DUT}  & $91.7_{\pm 0.23}$ & $92.6_{\pm 0.12}$ & $\mathbf{93.1_{\pm 0.05}}$ \\
        \textbf{ENG}  & $91.4_{\pm 0.23}$ & $92.6_{\pm 0.07}$ & $\mathbf{92.5_{\pm 0.10}}$ \\
        \textbf{FRA}  & $95.4_{\pm 0.14}$ & $95.9_{\pm 0.15}$ & $\mathbf{96.0_{\pm 0.21}}$ \\
        \textbf{GER}  & $94.2_{\pm 0.27}$ & $94.8_{\pm 0.15}$ & $\mathbf{95.0_{\pm 0.14}}$ \\
        \textbf{GRE}  & $69.6_{\pm 0.75}$ & $73.3_{\pm 0.21}$ & $\mathbf{73.4_{\pm 0.23}}$ \\
        \textbf{SLO}  & $63.0_{\pm 1.00}$ & $68.8_{\pm 0.41}$ & $\mathbf{69.0_{\pm 0.33}}$ \\
        \textbf{VIT}  & $76.5_{\pm 0.23}$ & $76.4_{\pm 0.32}$ & $\mathbf{76.8_{\pm 0.43}}$ \\
        \textbf{LAT}  & $82.6_{\pm 0.19}$ & $84.8_{\pm 0.25}$ & $\mathbf{84.9_{\pm 0.27}}$ \\
        \textbf{ICO}  & $\mathbf{60.1_{\pm 2.48}}$ & $60.0_{\pm 1.70}$ & $59.7_{\pm 2.34}$ \\
        \textbf{Average} & $80.5$            & $82.1$            & $\mathbf{82.3}$            \\
        \midrule
        \rowcolor[RGB]{230,230,230} \multicolumn{4}{c}{\bigstrut[t]\textbf{NER} (F1 score)} \\
        \midrule
        \bigstrut[t]\textbf{DUT}  & $73.4_{\pm 2.16}$ & $75.7_{\pm 1.33}$ & $\mathbf{75.5_{\pm 0.66}}$ \\
        \textbf{ENG}  & $83.8_{\pm 0.14}$ & $83.7_{\pm 0.50}$ & $\mathbf{84.1_{\pm 0.35}}$ \\
        \textbf{GER}  & $63.4_{\pm 0.89}$ & $65.7_{\pm 1.81}$ & $\mathbf{66.2_{\pm 1.78}}$ \\
        \textbf{SPA}  & $80.0_{\pm 0.14}$ & $80.7_{\pm 0.56}$ & $\mathbf{80.9_{\pm 0.22}}$ \\
        \textbf{W16}  & $19.6_{\pm 1.44}$ & $19.8_{\pm 1.58}$ & $\mathbf{21.7_{\pm 0.90}}$ \\
        \textbf{W17}  & $11.7_{\pm 2.78}$ & $12.4_{\pm 2.62}$ & $\mathbf{17.0_{\pm 4.06}}$ \\[0.2em]
        \textbf{Average} & $55.3$            & $56.3$            & $\mathbf{57.6}$            \\[0.3em]
        \multicolumn{2}{@{}l@{}}{\bigstrut[t]\textbf{Reduced-data regime}}&&
        \\
        \textbf{DUT}  & $50.1_{\pm 1.79}$ & $55.3_{\pm 4.06}$ & $\mathbf{59.5_{\pm 2.45}}$ \\
        \textbf{ENG}  & $70.9_{\pm 0.78}$ & $72.9_{\pm 2.10}$ & $\mathbf{75.2_{\pm 1.99}}$ \\
        \textbf{GER}  & $40.5_{\pm 0.93}$ & $47.7_{\pm 1.00}$ & $\mathbf{48.3_{\pm 0.75}}$ \\
        \textbf{SPA}  & $59.6_{\pm 1.59}$ & $65.7_{\pm 0.77}$ & $\mathbf{67.4_{\pm 1.66}}$ \\
        \textbf{W16}  & $\mathbf{08.8_{\pm 0.82}}$ & $06.0_{\pm 1.95}$ & $07.0_{\pm 1.66}$ \\
        \textbf{W17}  & $05.6_{\pm 2.92}$ & $06.6_{\pm 0.83}$ & $\mathbf{08.1_{\pm 0.85}}$ \\
        \textbf{Average} & $39.3$            & $42.3$            & $\mathbf{44.3}$            \\
        \bottomrule
    \end{tabular}

    \caption{Mean test scores for the three tasks. Best results are highlighted in bold (we ignore the ``refinement default'' in the comparison).}
    \label{tab:all_final}
\end{table}

\subsection{Tasks and Datasets}

We evaluate our model on three of sequence labeling tasks: joint word segmentation and part-of-speech (POS) tagging, POS tagging, and named entity recognition (NER).
Table~\ref{tab:data_stats} in Appendix~\ref{app:dataset_stats} summarizes the main statistics of the datasets used.

\paragraph{Joint Segmentation and POS Tagging.}
Following \citet{corro-etal-2025-bregman}, we model the joint word segmentation and POS tagging problem as a character sequence labeling problem in the BIES format \citep{ratinov-roth-2009-design}.
We use Chinese and Japanese datasets from the Universal Dependency Treebank 2.15 \citep[UD, ][]{nivre-etal-2020-universal} where the task is to segment the input character sequence into words while simultaneously assigning a POS tag to each word.

\paragraph{POS Tagging.}
We experiment with nine POS tagging datasets covering diverse languages and resource conditions:
Dutch-LassySmall, English-EWT, French-GSD, German-GSD, Ancient Greek-Perseus, Slovak-SNK, Vietnamese-VTB and Latvian-LVTB from UD 2.18\footnote{We take the XPOS annotations for all datasets except for Vietnamese-VTB for which we select the UPOS tags, as its XPOS tags are inconsistent.} and Icon 2016 \citep{ramesh2016postaggercodemixed} which is an English-Hindi social media code-switching dataset.

\paragraph{Named Entity Recognition.}
For NER, we use the CoNLL-2003 shared task datasets \citep{tjong-kim-sang-de-meulder-2003-introduction} for four languages: Dutch, English, German, and Spanish.
In addition, we evaluate on the noisy-domain social-media NER benchmarks WNUT-2016 \citep{strauss-etal-2016-results} and WNUT-2017 \citep{derczynski-etal-2017-results}, which contain informal text with non-standard spelling and capitalization drawn from platforms such as Twitter and Reddit.
These datasets are substantially smaller and noisier than CoNLL-2003, providing a challenging test of model robustness.

We report the micro F1-score for both NER and joint segmentation-POS tasks, whereas we report the predicted tag accuracy on the POS tagging tasks.

\paragraph{Low-resource setting.}
We additionally construct reduced training sets using a nominal target of 30\% of the original training sentence count.
We use a greedy tag-aware subsampling strategy \citep{yang2020simplefewshot}, with per-tag targets derived from the proportion of sentences containing each tag, see App.~\ref{app:subsampling}.
The resulting subset size can differ from the nominal target.

\begin{table}[t!]
    \setlength{\tabcolsep}{1pt}
    \setlength{\aboverulesep}{0pt}
    \setlength{\belowrulesep}{0pt}
    \setlength{\cmidrulesep}{0pt}
    \setlength{\cmidrulekern}{0pt}
    \small
    \centering

    \begin{tabular}{@{}l lcl @{\hspace{1em}} lcl@{}}
        \toprule
        \bigstrut[t]\textbf{NER} & \textbf{Baseline} & $\rightarrow$ & w/ transfer
        & \textbf{Refinement} & $\rightarrow$ & w/ transfer
        \\
        \midrule
        \bigstrut[t]\textbf{DUT}  & $73.4_{\pm 2.16}$ & $\rightarrow$ & $78.4_{\pm 0.22}$ & $75.9_{\pm 0.57}$ & $\rightarrow$ & $\mathbf{80.1_{\pm 0.17}}$ \\
        \textbf{ENG}  & $83.8_{\pm 0.14}$ & $\rightarrow$ & $84.1_{\pm 0.45}$ & $84.0_{\pm 0.45}$ & $\rightarrow$ & $\mathbf{85.5_{\pm 0.40}}$ \\
        \textbf{GER}  & $63.4_{\pm 0.89}$ & $\rightarrow$ & $68.5_{\pm 0.85}$ & $65.8_{\pm 1.20}$ & $\rightarrow$ & $\mathbf{72.0_{\pm 0.31}}$ \\
        \bottomrule
    \end{tabular}

    \caption{The average test score results for NER with transfer learning from POS.
    Refinement denotes plain refinement ($b=1$, $\gamma=0$, $\alpha_0 = 0$).}
    \label{tab:transfer_pos_ner}
\end{table}

\begin{figure}[t!]
    \centering
        \begin{tikzpicture}
\begin{axis}[
    small,
    width=\linewidth,
    height=4cm,
    axis background/.style={fill=white},
    xlabel={Prediction layer},
    ylabel={Test accuracy (\%)},
    xmin=-0.5, xmax=8.5,
    ymin=68.5, ymax=74.8,
    xtick={0,1,2,3,4,5,6,7,8},
    ytick={68,70,72,74,75},
    grid=major,
    grid style={dashed,gray!30},
    legend style={
        at={(0.50,+1.41)},
        anchor=north,
        legend columns=1,
        font=\small
    },
    every axis plot/.append style={thick}
]

\addplot[
    color=blue!70!black,
    mark=*,
    mark size=1.5pt,
    solid
] coordinates {
    (0, 68.76)
    (1, 71.78)
    (2, 73.27)
    (3, 73.30)
    (4, 73.57)
    (5, 73.86)
    (6, 73.86)
    (7, 74.01)
    (8, 74.40)
};

\addplot[
    color=red!70!black,
    dashed
] coordinates {(-0.5, 71.32) (8.5, 71.32)};

\end{axis}
\end{tikzpicture}
    \caption{Evolution of test accuracy across intermediate layers on ICON (results from a run on a single seed).
    The dashed red line indicates the test accuracy of the baseline.
    The solid blue line indicates the test accuracty for each intermediate prediction ($i \in \{0...l\!-\!1\}$) and output prediction ($i=8$) of the refinement model.
    By layer 5, the model reaches 99.3\% of the output layer accuracy.}
    \label{fig:layer_score}
\end{figure}
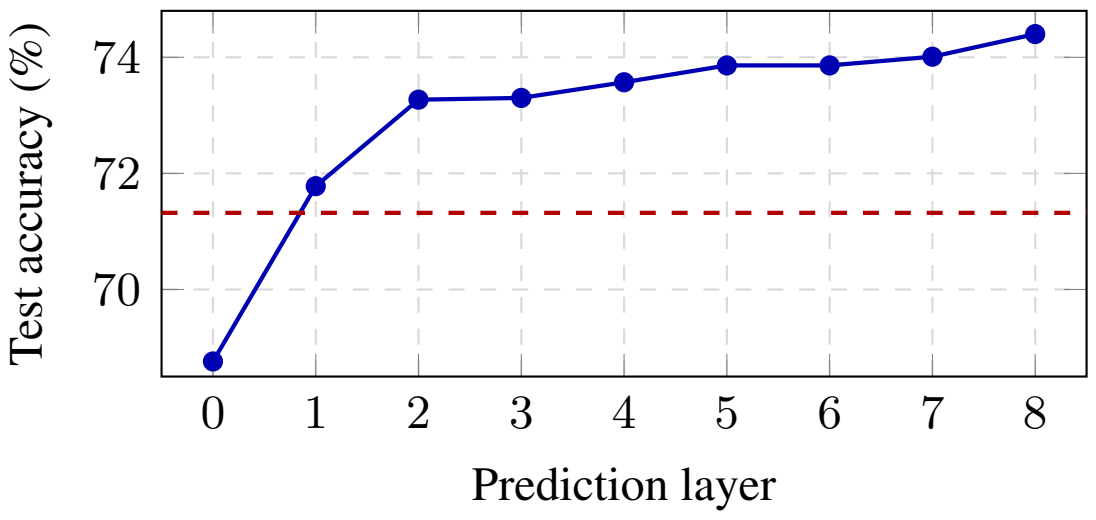

\subsection{Model Architecture and Hyperparameters} \label{sec:archi_hyper_ablation}

We first evaluate architectural choices and individual training mechanisms on ICON, a small, challenging dataset.
These experiments also serve as ablations.
We select settings by mean dev scores over three seeds, reporting test means for completeness.

\paragraph{Model architecture.}
We analyse two weight tying strategies.
Previous work on refinement architectures used a single model that is applied repeatidly on intermediate predictions \cite{lyu-etal-2019-semantic}.
We therefore test to tie weights of self-attention layers, that is a setting where all layers share the same parameters.
Second, we also test weight tying for the parameters of the MLPs $s^\text{(ref)}_{i-1}, i \in [l]$, and $s^{(out)}$ that compute tag weights.

Results are given in Table~\ref{tab:ablation_tying}.
Having separate parameters for each self-attention layers but tied parameters for the tag weight MLPs gives best results.
We therefore use this setting in the rest of experiments.\footnote{This means that the only extra parameter of the refinement model compared to the baseline is the tag embedding table $\mE$.}
Extra architecture ablation experiments are reported in Appendix~\ref{app:architecture-choices}.

\paragraph{Hyperparameters.}
Our refinement model introduces several hyperparameters.
We compare two different settings for hyperparameter selection.
\textbf{(i)} \emph{Refinement default} refers to hyperparameters selected on ICON and applied across datasets to test the transferability of the selected hyperparameters.
\textbf{(ii)} \emph{Refinement optimized} refers to hyperparameter selected specifically for each dataset.

To fix hyperparameters, we first tune each hyperparameter separately, and then search for the best combination.
Because results differences on the development data are small, particularly for $\gamma$, we use best-run dev scores to break ties.
The best results on ICON with all three mechanisms enabled is achieved using $b=0.8$, $\gamma_{\text{cm}}=0.1$, $\alpha_{\text{first},\text{log}}=0.3$.
Details are given in App.~\ref{app:hyperparam}.

\subsection{Results and Discussion}

Table~\ref{tab:all_final} gives the average score on the test set for joint segmentation-POS tagging (S\&P), POS and NER tasks, comparing the baseline model, the refinement model with a default setting and the improved refinement model (Refinement optimized).
In the full-data regime, Refinement optimized achieves higher mean test scores than the simple baseline on all 17 datasets, with gains reaching 5.3 F1 points on WNUT17.
The improvements observed vary from task to task:
in tasks with strong contextual dependencies between tokens as NER and joint S\&P, the improvements over the simple model are larger.
The iterative refinements take into account neighboring predictions to model structural dependencies between labels.
For some POS tagging tasks with larger datasets (DUT, ENG, FRA, GER), scores already exceed 94\% accuracy.
Thus, the improvements in this case are marginal.

\paragraph{Low-resource regime.}
In the reduced-data regime, Refinement optimized outperforms the simple model on 15 of the 17 datasets, with average gains of 2.9 F1 points for S\&P, 1.8 percentage points of POS accuracy, and 5.0 F1 points for NER.
These average gains are larger than in the full-data regime, with particularly strong improvements on Dutch NER (+9.4 F1 points) and Slovak POS tagging (+6.0 percentage points).
The fixed ICON-selected default configuration also improves average scores in all three task groups, indicating that these aggregate benefits persist without dataset-specific hyperparameter selection.

\paragraph{Intermediate predictions.}
Test accuracy of each intermediate layer on the ICON POS tagging task are given in Figure~\ref{fig:layer_score}.
The first non-contextual prediction ($i=0$) sits well below the simple baseline, but a single refinement step ($i=1$) is already sufficient to surpass it, confirming that the drift states provide useful corrective signal from the earliest stages.
Most of the gains are concentrated in the first two refinement layers, after which the curve enters a gentle plateau: by layer 5 the model reaches 99.3\% of its final accuracy, and deeper layers contribute only marginal improvements.

This trajectory has two practical implications.
First, it validates that our training stabilizers successfully prevent the intermediate layers from collapsing into trivial copies of one another: each layer up to $i=5$ contributes distinct, measurable progress.
Second, it shows that refinement is compatible with strict compute budgets.
In latency-sensitive or resource-constrained deployments, one can stop at an intermediate layer and still retain the bulk of the accuracy gains, a flexibility that single-pass architectures do not offer.
The diminishing returns beyond layer 5 also suggest that the depth-scheduled loss targets of Section~\ref{sec:training_objective} succeed in their goal: early layers are encouraged to explore and correct, while deeper layers converge to a stable prediction without overfitting the training data.

\paragraph{Transfer learning.}
Pretrained BERT-style models have a different architecture than our refinement model, and it is therefore non-trivial to adapt them for our setting.\footnote{We nonetheless give experimental results for a simple and ``naive'' adaptation in App.~\ref{app:refinement_bert}.}
Therefore, we instead provide a proof of concept of pre-training and transfer learning capabilities of our refinement architecture through supervised cross-task transfer.

We pre-train both the simple and refinement models on POS tagging and subsequently fine-tune them on NER in the same language, evaluating Dutch, English, and German.
We transfer the input embedding parameters and self-attention encoder, while reinitializing the prediction heads and, for refinement, the tag embeddings and sampling priors for the NER label inventory.
All parameters are then fine-tuned on NER.

Table~\ref{tab:transfer_pos_ner} compares mean test F1 scores with and without POS pre-training.
Both models benefit from transfer in all three languages.
For refinement, the gains are 4.2, 1.5, and 6.2 F1 points on Dutch, English, and German, respectively.
The transferred refinement model also outperforms the transferred simple model by 1.7, 1.4, and 3.5 F1 points, respectively.
These results support the transferability of refinement-trained encoders across tasks with different label inventories, even when the tag-specific components must be learned anew.

\section{Conclusion}

We revisited iterative refinement for the transformer architecture for sequence labeling.
We condition self-attention on embedded intermediate predictions, without directly adding them to the residual bypass.
We combine this architecture with three complementary training stabilizers to reduce the mismatch between training and inference.
Our discriminative refinement model consistently outperformed strong single-pass baselines across all evaluated tasks, yielding reliable gains and practical early-stopping trade-offs between compute and performance.
Supervised POS-to-NER transfer further improved NER performance, providing a proof of concept of the model's pre-training and transfer learning capabilities.

\section*{Limitations}

A principal limitation of our framework is the proliferation of hyperparameters: gold-probability caps, prior coefficients, interpolation schedules, and layer-wise configurations that complicate tuning and risk combinatorial explosion in practice.
However, even the fixed ICON-selected default configuration improves average scores over the simple baseline in all three task groups under both data regimes.

A current limitation of our refinement strategy is that it cannot be directly incorporated in pre-trained BERT-like encoders.
These encoders were pre-trained without prediction refinement, which may help explain the limited benefit of introducing it only during fine-tuning, as we experiment (see App.~\ref{app:refinement_bert}).
Our POS-to-NER transfer results motivate BERT-style pre-training with refinement incorporated from the outset, potentially improving downstream performance over conventional BERT-like models; a direct comparison remains future work.

\section*{Acknowledgments}

We thank Joseph Le Roux for fruitful discussions.
This work is supported by the SEMIAMOR (CE23-2023-0005) and InExtenso (ANR-23-IAS1-0004) project grants given by the French National Research Agency (ANR).
This work was granted access to the HPC resources of IDRIS under the allocation 2025-AD011015801R1 made by GENCI.

\bibliography{references}

\clearpage
\appendix

\section{Equivalence of the Constrained and Regularized Problems} \label{app:proof_equivalence_constr_reg}

To obtain a tractable solution, we dualize only the cross-entropy constraint in problem~(\ref{eq:constrained-softmax-w-prior}), retaining the gold-probability cap.
The partial Lagrangian is\footnote{The term $\gamma \lambda$ is constant with respect to $\vp$ and therefore does not affect this maximizer.}
\begin{align*}
    \mathcal{L}(\vp, \gamma)
    &=
    \langle \vp, \vw \rangle + H[\vp]
    -\gamma \bigl( H[\vp, \vq] - \lambda \bigr),
    \\
    &\qquad \text{with} ~ \gamma\geq 0.
\end{align*}
The objective is strictly concave in $\vp$ and both constraints are affine.

If the constrained problem~(\ref{eq:constrained-softmax-w-prior}) admits a feasible distribution with full support, strong duality guarantees an optimal multiplier $\gamma^*\geq0$ such that the constrained problem and the regularized problem~(\ref{eq:csoftmax-regularized}), evaluated at $\gamma=\gamma^*$, have the same unique solution (proof below).

In practice, we therefore tune the regularization strength $\gamma$ directly, rather than solving for a multiplier for each prediction.
This corresponds to an implicit cross-entropy bound $\lambda_\gamma = H[\mathrm{csoftmax} (\vw; \gamma,\vq,t,b),\vq]$, which depends on the current logits and prior.

We show that problems~(\ref{eq:constrained-softmax-w-prior}) and~(\ref{eq:csoftmax-regularized}) have the same unique optimizer for corresponding choices of $\lambda$ and $\gamma$, under the feasibility assumption stated below.
\begin{proof}
    Let $F(\vp) = \langle \vp, \vw \rangle + H[\vp]$ and $h(\vp) = H[\vp, \vq]$.
    Let $\mathcal{C}_{t,b} = \{\vp\in\triangle(k):\evp_t\leq b\}$.

    Assume that there exists $\bar{\vp} \in \triangle(k)$ with $\bar{\evp}_i > 0$ for all $i$, $\bar{\evp}_t \leq b$, and $h(\bar{\vp}) \leq \lambda$, a feasible solution of problem (\ref{eq:constrained-softmax-w-prior}).

    Given also that $F(\vp)$ is strictly concave and the constraints affine, refined Slater's condition then guarantees strong duality and an optimal multiplier $\gamma^* \geq 0$ \citep[Section~5.2.3, Eq.~(5.27)]{boyd2004convex}.
    Let $\vp^*$ denote the constrained optimizer.
    The saddle-point conditions imply that $\vp^*$ maximizes $F(\vp)-\gamma^*h(\vp)$ over $\mathcal{C}_{t,b}$, and complementary slackness gives $\gamma^*(h(\vp^*)-\lambda)=0$ \citep[Sections~5.4.2 and~5.5.2]{boyd2004convex}.
    Strict concavity of $F$ makes this optimizer unique.

    For the converse, fix any $\gamma\geq0$, let $\vp_\gamma$ maximize $F(\vp)-\gamma h(\vp)$ over $\mathcal{C}_{t,b}$, and set $\lambda_\gamma=h(\vp_\gamma)$.
    For every $\vp\in\mathcal{C}_{t,b}$ satisfying $h(\vp)\leq\lambda_\gamma$,
    \begin{align*}
        F(\vp)
        &=
        F(\vp)-\gamma h(\vp)+\gamma h(\vp)\\
        &\leq
        F(\vp_\gamma)-\gamma h(\vp_\gamma)
        +\gamma\lambda_\gamma\\
        &=F(\vp_\gamma).
    \end{align*}
    Hence $\vp_\gamma$ is also the unique optimizer of the constrained problem with bound $\lambda_\gamma$.
\end{proof}

\section{Solution to The Constrained-Regularized Softmax} \label{app:proof_csoftmax_solution}

The exact solution of the regularized, capped problem in~(\ref{eq:csoftmax-regularized}) is for all $t \in T$:
\[
    \evp^*_{t} =
        \begin{cases}
            \widehat{\evp}_{t} \quad & \text{if } \widehat{\evp}_{t^*} \leq b, \\
            b \quad & \text{if } \widehat{\evp}_{t^*} > b \text{ and } t = t^* \text, \\
            \frac{1-b}{1-\widehat{\evp}_{t^*}} \cdot \widehat{\evp}_{t} \quad & \text{if } \widehat{\evp}_{t^*} > b \text{ and } t \neq t^*.
        \end{cases}
\]
When the cap is active, the excess gold probability is redistributed proportionally among the remaining tags.

Below is a proof of the solution of the problem in Eq.~(\ref{eq:csoftmax-regularized}).
\begin{proof}
Let
\begin{align*}
    Z=\sum_{t'\in T}\exp(w_{t'}+\gamma\log q_{t'}), \\
    \widehat{\vp}=\mathrm{softmax}(\vw+\gamma\log\vq).
\end{align*}
The objective can be rewritten as
\[
    \langle\vp,\vw\rangle+H[\vp]-\gamma H[\vp,\vq]
    =\log Z-\KL(\vp\|\widehat{\vp}),
\]
where $\KL$ denotes Kullback-Leibler divergence.
Thus, maximizing the objective is equivalent to minimizing $\KL(\vp\|\widehat{\vp})$ subject to $\evp_t\leq b$.

If $\widehat{\evp}_t\leq b$, then $\widehat{\vp}$ is feasible.
Nonnegativity of KL divergence, with equality only for identical distributions, makes it the unique optimizer.

Otherwise, $\widehat{\evp}_t>b$, and hence $b<1$.
Define
\[
    c=\frac{1-b}{1-\widehat{\evp}_t},
    \qquad
    \evp_t^*=b,
    \qquad
    \evp_{t'}^*=c\,\widehat{\evp}_{t'}
    \quad(t'\neq t).
\]
This distribution is feasible and strictly positive.
For any feasible $\vp$, expanding the divergences gives
\begin{align*}
    &\KL(\vp\|\widehat{\vp})
      -\KL(\vp^*\|\widehat{\vp})\\
    &\quad=
      \KL(\vp\|\vp^*)
      +\sum_{t'\in T}
        (\evp_{t'}-\evp_{t'}^*)
        \log\frac{\evp_{t'}^*}{\widehat{\evp}_{t'}}\\
    &\quad=
      \KL(\vp\|\vp^*)
      +(b-\evp_t)
        \log\frac{c\,\widehat{\evp}_t}{b}.
\end{align*}
The first term is nonnegative.
The second is also nonnegative because $\evp_t\leq b$ and
\[
    \frac{c\,\widehat{\evp}_t}{b}
    =
    \frac{(1-b)\widehat{\evp}_t}
         {b(1-\widehat{\evp}_t)}
    >1,
\]
where the strict inequality follows from $\widehat{\evp}_t>b$.
Consequently, $\vp^*$ minimizes the divergence.
Equality requires $\KL(\vp\|\vp^*)=0$, hence $\vp=\vp^*$, establishing uniqueness.
\end{proof}

\section{Dataset Statistics} \label{app:dataset_stats}

\setlength{\tabcolsep}{3pt}
\begin{table*}[!ht]
    \tiny
    \centering
    \begin{tabular}{l ababa c babab c ababa} \toprule
        & \multicolumn{5}{c}{\textbf{Train}}
        && \multicolumn{5}{c}{\textbf{Dev}}
        && \multicolumn{5}{c}{\textbf{Test}}
        \\
        \cmidrule{2-6}
        \cmidrule{8-12}
        \cmidrule{14-18}
        \textbf{Dataset}
        & Size & \makecell{Total\\\# words} & \makecell{Avg.\\\# words} & \makecell{\# unique\\words} & \makecell{\# unique\\tags}
        && Size & \makecell{Total\\\# words} & \makecell{Avg.\\\# words} & \makecell{\# unique\\words} & \makecell{\# unique\\tags}
        && Size & \makecell{Total\\\# words} & \makecell{Avg.\\\# words} & \makecell{\# unique\\words} & \makecell{\# unique\\tags}
        \\
        \midrule
        \multicolumn{18}{l}{\textbf{Joint segmentation-tagging}}
        \\
        \midrule
        Chinese
        & $3997$ & $156297$ & $39$ & $3450$ & $104$
        && $500$ & $20000$ & $40$ & $1975$ & $80$
        && $500$ & $19206$ & $38$ & $1869$ & $74$
        \\
        Japanese
        & $7050$ & $277213$ & $39$ & $2854$ & $58$
        && $507$ & $20132$ & $39$ & $1530$ & $55$
        && $543$ & $21322$ & $39$ & $1494$ & $55$
        \\
        \midrule
        \multicolumn{18}{l}{\textbf{Tagging}}
        \\
        \midrule
        Dutch
        & $13200$ & $239324$ & $18$ & $29334$ & $12$
        && $1483$ & $28070$ & $18$ & $6542$ & $12$
        && $1662$ & $28896$ & $17$ & $6096$ & $12$
        \\
        English
        & $12023$ & $204058$ & $16$ & $19497$ & $49$
        && $1901$ & $25049$ & $13$ & $5440$ & $49$
        && $1926$ & $24943$ & $12$ & $5565$ & $48$
        \\
        French
        & $14450$ & $354652$ & $24$ & $42282$ & $16$
        && $1476$ & $35721$ & $24$ & $9273$ & $16$
        && $416$ & $10018$ & $24$ & $3278$ & $16$
        \\
        German
        & $13814$ & $263791$ & $19$ & $49498$ & $52$
        && $799$ & $12480$ & $15$ & $4011$ & $49$
        && $967$ & $16488$ & $17$ & $5422$ & $49$
        \\
        Greek
        & $11476$ & $159895$ & $13$ & $33237$ & $810$
        && $1137$ & $22135$ & $19$ & $6899$ & $473$
        && $1306$ & $20959$ & $16$ & $7314$ & $472$
        \\
        Slovak
        & $8483$ & $80874$ & $9$ & $21091$ & $957$
        && $1060$ & $12754$ & $12$ & $5954$ & $597$
        && $1061$ & $12744$ & $12$ & $5957$ & $598$
        \\
        Vietnamese
        & $1400$ & $20215$ & $14$ & $3867$ & $17$
        && $1123$ & $26162$ & $23$ & $4817$ & $17$
        && $800$ & $11692$ & $14$ & $2474$ & $17$
        \\
        Latvian
        & $15014$ & $258221$ & $17$ & $50417$ & $1813$
        && $2103$ & $34723$ & $16$ & $12202$ & $1161$
        && $2407$ & $37318$ & $15$ & $12841$ & $1138$
        \\
        Icon
        & $1875$ & $31912$ & $17$ & $8478$ & $43$
        && $235$ & $4652$ & $19$ & $2058$ & $37$
        && $245$ & $4097$ & $16$ & $1894$ & $39$
        \\
        \midrule
        \multicolumn{18}{l}{\textbf{NER}}
        \\
        \midrule
        CoNLL03 Dutch
        & $13059$ & $198573$ & $15$ & $27482$ & $9$
        && $2254$ & $36628$ & $16$ & $8027$ & $9$
        && $4167$ & $67630$ & $16$ & $11753$ & $9$
        \\
        CoNLL03 English
        & $13862$ & $203442$ & $14$ & $23564$ & $9$
        && $3235$ & $51347$ & $15$ & $9963$ & $9$
        && $3420$ & $46402$ & $13$ & $9470$ & $9$
        \\
        CoNLL03 German
        & $12015$ & $206081$ & $17$ & $32852$ & $9$
        && $2840$ & $51249$ & $18$ & $12677$ & $9$
        && $2950$ & $51400$ & $17$ & $12602$ & $9$
        \\
        CoNLL03 Spanish
        & $7224$ & $263339$ & $36$ & $26080$ & $9$
        && $1625$ & $52419$ & $32$ & $9590$ & $9$
        && $1350$ & $51163$ & $37$ & $9047$ & $9$
        \\
        WNUT16
        & $2393$ & $46468$ & $19$ & $10585$ & $21$
        && $999$ & $16260$ & $16$ & $6254$ & $20$
        && $3844$ & $61902$ & $16$ & $18316$ & $21$
        \\
        WNUT17
        & $3392$ & $62728$ & $18$ & $14876$ & $13$
        && $1008$ & $15732$ & $15$ & $4100$ & $13$
        && $1257$ & $23364$ & $18$ & $6318$ & $13$
        \\
        \bottomrule
    \end{tabular}
    \caption{Dataset statistics.}
    \label{tab:data_stats}
\end{table*}

Table~\ref{tab:data_stats} reports the main statistics of all datasets used in our experiments.
We cover a diverse set of languages, resource conditions, and tag inventories.
Joint segmentation-POS labels combine BIES boundary markers with POS tags.
The largest training-tag inventories occur in Latvian, Slovak, and Ancient Greek POS tagging.
POS tagging datasets vary widely in size, from the low-resource Icon benchmark (1875 training sentences) to the larger French and German treebanks (14k+ sentences).
The NER benchmarks include both clean newswire text (CoNLL-2003) and noisy social-media data (WNUT-2016/2017), the latter being substantially smaller and more lexically diverse.
These differences allow us to test the robustness of the refinement model across data regimes.

\section{Model Architecture Choices} \label{app:architecture-choices}

\begin{table*}[th!]
    \setlength{\tabcolsep}{3pt}
    \setlength{\aboverulesep}{0pt}
    \setlength{\belowrulesep}{0pt}
    \setlength{\cmidrulesep}{0pt}
    \setlength{\cmidrulekern}{0pt}
    \small
    \centering
    \begin{tabular}{lll cc}
        \toprule
        \multicolumn{3}{l}{\textbf{Model}} &
        \makecell{\textbf{\bigstrut[t] Avg.\ dev}\\\textbf{score}} &
        \makecell{\textbf{\bigstrut[t]Avg.\ test}\\\textbf{score}}
        \\
        \midrule
        \multicolumn{3}{l}{\bigstrut[t]\textbf{Baseline}} & $76.1_{\pm 0.26}$ & $70.8_{\pm 0.46}$
        \\
        \midrule
        \multicolumn{5}{l}{\bigstrut[t]\textbf{Refinement}} \\
        \underline{\bigstrut[t]Drift injection} & \underline{Train intermediate prediction} & \underline{Test intermediate prediction} & & \\
        None & None & Argmax                            & $76.4_{\pm 0.32}$ & $72.3_{\pm 0.30}$ \\
        After residual & Argmax & Argmax                & $75.9_{\pm 0.19}$ & $71.5_{\pm 0.55}$ \\
        After residual & Sampling & Argmax              & $\mathbf{76.5_{\pm 0.48}}$ & $72.6_{\pm 0.42}$ \\
        Before residual & Sampling & Argmax             & $75.4_{\pm 0.28}$ & $71.8_{\pm 0.20}$ \\
        After residual & Gumbel-Softmax & Soft Mixture  & $76.1_{\pm 0.12}$ & $72.4_{\pm 0.70}$ \\
        After residual & Gumbel-Softmax & Argmax        & $76.3_{\pm 0.19}$ & $72.6_{\pm 0.57}$ \\
        \bottomrule
    \end{tabular}
    \caption{Ablation on the choice of drift injection design and the prediction mechanism during train and test.
    For \emph{Drift Injection}: \emph{None} means no prediction injection into the following layers, \emph{Before the residual} corresponds to injecting the drift state into the residual stream and \emph{After the residual} corresponds to injecting the drift after the residual stream as presented in Section~\ref{sec:refinement_model}.
    For \emph{Train intermediate prediction}: \emph{None} means no intermediate prediction during training, \emph{Argmax} and \emph{Sampling} do not propagate gradient whereas \emph{Gumbel-Softmax} does.
    For \emph{Test intermediate prediction}: \emph{Soft Mixture} uses the prediction distribution to create a convex combination of the prediction embeddings.}
    \label{tab:ablation_vanilla_sa}
\end{table*}

In this section we compare several architecture choices for the refinement neural network:
\begin{itemize}\item Wether the drift injection should happen before or after the residual connection of the self-attentive layer;\item Wether we should sample or taje the best prediction for intermediate predictions during training;\item Wether we should rely on the Gumbel-Softmax operator as a differentiable sampling mechanism for intermediate predictions \citep{maddison2017concretedistribution,jang2017gumbelsoftmax}.
\end{itemize}
Results are given in Table \ref{tab:ablation_vanilla_sa}.

We observe that our new drift injection architecture is substantially better than naive drift injection before the residual stream.
Auxiliary prediction without drift injection improves mean dev accuracy over the basic model (76.4\% versus 76.1\%), while our refinement architecture achieves the highest mean dev accuracy at 76.5\%.
We can see also that a Gumbel-Softmax reparametrization slightly underperforms the hard prediction sampling approach.

\section{Hyperparameter Selection} \label{app:hyperparam}

This appendix summarizes our hyperparameter-selection procedure.
Following the hyperparameter search strategy described in Section~\ref{sec:archi_hyper_ablation}, we first vary each hyperparameter in isolation while disabling the others, then combine the best individual settings for the final experiments.
We compare configurations using dev scores averaged over three random seeds.
The notation is as follows: $b$ denotes the gold-probability cap (Section~\ref{sec:latent_predictions}); $\gamma$ denotes the prior injection coefficient, with subscripts \emph{first} (first-layer prior) and \emph{c.m.}\ (confusion-matrix prior); $\alpha$ denotes the loss-interpolation coefficient, with subscripts \emph{unif} (uniform prior) and \emph{first} (first-layer prior), and schedule \emph{lin} (linear) or \emph{log} (logarithmic).
The baseline \emph{Refinement} corresponds to $b=1.0$ (no capping), $\gamma=0$ (no prior), and $\alpha=0$ (hard gold targets).

Our selection strategy proceeds in two stages.
First, we isolate the effect of each hyperparameter individually on the Icon POS dataset (Table~\ref{tab:individual_improvements}), which is small and hard enough to exhibit a large dynamic range.
From this stage we select $b=0.8$ for gold capping, $\gamma=0.1$ for prior injection, and $\alpha=0.3$ with a logarithmic schedule for loss interpolation.
Second, we evaluate all combinations of these hyperparameters on every dataset, and for each dataset we retain the configuration with the best average dev score as our Refinement optimized model.

\begin{table*}[t]
    \setlength{\tabcolsep}{5pt}
    \setlength{\aboverulesep}{0pt}
    \setlength{\belowrulesep}{0pt}
    \setlength{\cmidrulesep}{0pt}
    \setlength{\cmidrulekern}{0pt}
    \small
    \centering
    \begin{tabular}{l cc c}
        \toprule
        &
        \makecell{\textbf{Avg.\ dev}\\\textbf{score}} &
        \makecell{\textbf{Avg.\ test}\\\textbf{score}} &
        \makecell{\textbf{Best dev}\\\textbf{score}}
        \\
        \midrule
        \textbf{Baseline} &
        $76.13_{\pm 0.26}$ & $70.75_{\pm 0.46}$ &
        $76.44$
        \\
        \midrule
        \textbf{Refinement} &
        $76.45_{\pm 0.48}$ & $72.56_{\pm 0.42}$ &
        $77.02$
        \\[0.5em]
        ~ + g.c.\ $b = 0.9$ &
        $76.48_{\pm 0.46}$ & $72.57_{\pm 0.50}$ & $77.13$
        \\
        ~ + g.c.\ $b = 0.8$ &
        $76.54_{\pm 0.32}$ & $72.73_{\pm 0.82}$ & $76.93$
        \\[0.5em]
        ~ + prior first $\gamma = 0.1$ &
        $76.37_{\pm 0.34}$ & $72.93_{\pm 0.74}$ & $76.78$
        \\
        ~ + prior first $\gamma = 0.2$ &
        $76.33_{\pm 0.11}$ & $72.00_{\pm 0.50}$ & $76.46$
        \\
        ~ + prior first $\gamma = 0.3$ &
        $76.43_{\pm 0.24}$ & $72.74_{\pm 0.47}$ & $76.76$
        \\
        ~ + prior first $\gamma = 0.4$ &
        $76.61_{\pm 0.10}$ & $71.99_{\pm 0.56}$ & $76.74$
        \\[0.5em]
        ~ + prior c.m.\ $\gamma = 0.1$ &
        $76.55_{\pm 0.29}$ & $72.74_{\pm 0.28}$ & $76.96$
        \\
        ~ + prior c.m.\ $\gamma = 0.2$ &
        $76.35_{\pm 0.61}$ & $72.15_{\pm 0.40}$ & $77.19$
        \\
        ~ + prior c.m.\ $\gamma = 0.3$ &
        $76.23_{\pm 0.27}$ & $71.81_{\pm 0.26}$ & $76.55$
        \\
        ~ + prior c.m.\ $\gamma = 0.4$ &
        $76.38_{\pm 0.38}$ & $71.61_{\pm 0.61}$ & $76.91$
        \\[0.5em]
        ~ + inter.\ unif.\ $\alpha = 0.1$, linear &
        $76.72_{\pm 0.25}$ & $72.78_{\pm 0.28}$ & $77.06$
        \\
        ~ + inter.\ unif.\ $\alpha = 0.2$, linear &
        $76.96_{\pm 0.28}$ & $72.86_{\pm 0.48}$ & $77.34$
        \\
        ~ + inter.\ unif.\ $\alpha = 0.3$, linear &
        $77.24_{\pm 0.11}$ & $72.96_{\pm 0.07}$ & $77.36$
        \\
        ~ + inter.\ unif.\ $\alpha = 0.4$, linear &
        $77.17_{\pm 0.16}$ & $72.72_{\pm 0.31}$ & $77.39$
        \\
        ~ + inter.\ unif.\ $\alpha = 0.5$, linear &
        $77.07_{\pm 0.19}$ & $72.73_{\pm 0.17}$ & $77.30$
        \\[0.5em]
        ~ + inter.\ unif.\ $\alpha = 0.1$, log &
        $76.75_{\pm 0.21}$ & $72.65_{\pm 0.27}$ & $77.04$
        \\
        ~ + inter.\ unif.\ $\alpha = 0.2$, log &
        $77.18_{\pm 0.08}$ & $72.89_{\pm 0.52}$ & $77.24$
        \\
        ~ + inter.\ unif.\ $\alpha = 0.3$, log &
        $77.27_{\pm 0.27}$ & $72.87_{\pm 0.33}$ & $77.52$
        \\
        ~ + inter.\ unif.\ $\alpha = 0.4$, log &
        $77.26_{\pm 0.36}$ & $72.95_{\pm 0.60}$ & $77.75$
        \\
        ~ + inter.\ unif.\ $\alpha = 0.5$, log &
        $77.17_{\pm 0.48}$ & $72.64_{\pm 0.29}$ & $77.62$
        \\[0.5em]
        ~ + inter.\ first $\alpha = 0.1$, linear &
        $77.42_{\pm 0.19}$ & $73.02_{\pm 0.25}$ & $77.62$
        \\
        ~ + inter.\ first $\alpha = 0.2$, linear &
        $77.51_{\pm 0.43}$ & $73.13_{\pm 0.49}$ & $78.01$
        \\
        ~ + inter.\ first $\alpha = 0.3$, linear &
        $77.57_{\pm 0.33}$ & $73.86_{\pm 0.43}$ & $77.99$
        \\
        ~ + inter.\ first $\alpha = 0.4$, linear &
        $77.69_{\pm 0.06}$ & $73.86_{\pm 0.25}$ & $77.77$
        \\
        ~ + inter.\ first $\alpha = 0.5$, linear &
        $77.62_{\pm 0.17}$ & $73.56_{\pm 0.30}$ & $77.84$
        \\[0.5em]
        ~ + inter.\ first $\alpha = 0.1$, log &
        $77.40_{\pm 0.23}$ & $73.26_{\pm 0.32}$ & $77.69$
        \\
        ~ + inter.\ first $\alpha = 0.2$, log &
        $77.53_{\pm 0.45}$ & $73.66_{\pm 0.52}$ & $78.10$
        \\
        ~ + inter.\ first $\alpha = 0.3$, log &
        $77.79_{\pm 0.13}$ & $73.78_{\pm 0.29}$ & $77.97$
        \\
        ~ + inter.\ first $\alpha = 0.4$, log &
        $77.37_{\pm 0.23}$ & $73.16_{\pm 0.18}$ & $77.69$
        \\
        ~ + inter.\ first $\alpha = 0.5$, log &
        $77.43_{\pm 0.23}$ & $73.61_{\pm 0.32}$ & $77.73$
        \\
        \bottomrule
    \end{tabular}
    \caption{Experiment on POS tagging datasets. Individual improvements over simple refinement model: gold capping, prior \{first, c.m.\}, loss interpolation \{uniform, first\}, loss interpolation coefficient decay schedule \{linear, logarithmic\}.}
    \label{tab:individual_improvements}
\end{table*}

\begin{table*}[t]
    \setlength{\tabcolsep}{1pt}
    \setlength{\aboverulesep}{0pt}
    \setlength{\belowrulesep}{0pt}
    \setlength{\cmidrulesep}{0pt}
    \setlength{\cmidrulekern}{0pt}
    \small
    \centering
    \begin{tabular}{l ccc}
        \toprule
        &
        \multicolumn{3}{c}{\textbf{Icon}}
        \\
        \cmidrule{2-4}
        &
        \makecell{\textbf{Avg.\ dev}\\\textbf{score}} &
        \makecell{\textbf{Avg.\ test}\\\textbf{score}} &
        \makecell{\textbf{Best dev}\\\textbf{score}}
        \\
        \midrule
        \textbf{Simple}                                                                                                & $76.13_{\pm 0.26}$ & $70.75_{\pm 0.46}$ & $76.44$ \\
        \midrule                   
        \textbf{Refinement} - no sampling                                                                              & $75.87_{\pm 0.19}$ & $71.51_{\pm 0.55}$ & $76.14$ \\
        \midrule                   
        \textbf{Refinement}                                                                                            & $76.45_{\pm 0.48}$ & $72.56_{\pm 0.42}$ & $77.02$ \\[0.5em]
        + $b = 0.8$, $\gamma_\text{first} = 0.1$, $\alpha_\text{first,log} = 0.3$                                      & $77.68_{\pm 0.35}$ & $73.25_{\pm 0.44}$ & $78.12$ \\
        + $b = 0.8$, $\gamma_\text{cm} = 0.1$, $\alpha_\text{first,log} = 0.3$                                         & $77.74_{\pm 0.50}$ & $73.79_{\pm 0.44}$ & $78.40$ \\[0.5em]
        + $b = 0.8$, $\gamma_\text{first} = 0.1$, \textcolor{Gray}{$\alpha = 0.0$}                                     & $76.50_{\pm 0.41}$ & $72.13_{\pm 0.57}$ & $77.04$ \\
        + $b = 0.8$, $\gamma_\text{cm} = 0.1$, \textcolor{Gray}{$\alpha = 0.0$}                                        & $76.58_{\pm 0.32}$ & $72.84_{\pm 0.54}$ & $76.89$ \\[0.5em]
        + $b = 0.8$, \textcolor{Gray}{$\gamma = 0.0$}, $\alpha_\text{first,log} = 0.3$                                 & $77.65_{\pm 0.37}$ & $73.56_{\pm 0.35}$ & $78.16$ \\[0.5em]
        + \textcolor{Gray}{$b = 1.0$}, $\gamma_\text{first} = 0.1$, $\alpha_\text{first,log} = 0.3$                    & $77.52_{\pm 0.19}$ & $73.66_{\pm 0.28}$ & $77.71$ \\
        + \textcolor{Gray}{$b = 1.0$}, $\gamma_\text{cm} = 0.1$, $\alpha_\text{first,log} = 0.3$                       & $77.72_{\pm 0.34}$ & $73.59_{\pm 0.23}$ & $77.97$ \\[0.5em]
        + $b = 0.8$, \textcolor{Gray}{$\gamma = 0.0$}, \textcolor{Gray}{$\alpha_\text{first,log} = 0.0$}               & $76.54_{\pm 0.32}$ & $72.73_{\pm 0.82}$ & $76.93$ \\
        + \textcolor{Gray}{$b = 1.0$}, $\gamma_\text{first} = 0.1$, \textcolor{Gray}{$\alpha_\text{first,log} = 0.0$}  & $76.37_{\pm 0.34}$ & $72.93_{\pm 0.74}$ & $76.78$ \\
        + \textcolor{Gray}{$b = 1.0$}, $\gamma_\text{cm} = 0.1$, \textcolor{Gray}{$\alpha_\text{first,log} = 0.0$}     & $76.55_{\pm 0.29}$ & $72.74_{\pm 0.28}$ & $76.96$ \\
        + \textcolor{Gray}{$b = 1.0$}, \textcolor{Gray}{$\gamma = 0.0$}, $\alpha_\text{first,log} = 0.3$               & $\mathbf{77.79_{\pm 0.13}}$ & $73.78_{\pm 0.29}$ & $77.97$ \\
        \bottomrule
    \end{tabular}
    \caption{Individual improvements over simple refinement model via combinations of best individual improvements, for ICON POS tagging dataset.
    In bold are noted the experiments with the best average dev score.}
    \label{tab:combinations_pos_icon}
\end{table*}

\section{Refinement on Pre-trained BERT-like Models} \label{app:refinement_bert}

\begin{table}[!ht]
    \setlength{\tabcolsep}{10pt}
    \setlength{\aboverulesep}{0pt}
    \setlength{\belowrulesep}{0pt}
    \setlength{\cmidrulesep}{0pt}
    \setlength{\cmidrulekern}{0pt}
    \small
    \centering
    \begin{tabular}{l ll}
        \toprule
        \textbf{NER} & \textbf{Baseline} & \makecell[l]{\textbf{Refinement}\\optimized\\2 last layers}
        \\
        \midrule
        \multicolumn{3}{l}{\textbf{\texttt{bert-base-multilingual-cased}}}
        \\
        \textbf{DUT}  & $\mathbf{91.2_{\pm 0.08}}$ & $90.9_{\pm 0.19}$ \\ 
        \textbf{ENG}  & $\mathbf{91.0_{\pm 0.17}}$ & $91.0_{\pm 0.18}$ \\
        \textbf{GER}  & $82.1_{\pm 0.81}$ & $\mathbf{82.4_{\pm 0.36}}$ \\
        \textbf{SPA}  & $\mathbf{87.7_{\pm 0.43}}$ & $87.4_{\pm 0.42}$ \\
        \textbf{W16}  & $49.2_{\pm 0.23}$ & $\mathbf{49.3_{\pm 1.66}}$ \\
        \textbf{W17}  & $47.2_{\pm 1.03}$ & $\mathbf{48.6_{\pm 0.94}}$ \\
        \textbf{Avg.} & $74.7$ & $\mathbf{74.9}$ \\
        \midrule
        \multicolumn{3}{l}{\textbf{\texttt{ModernBERT-base}}}
        \\
        \textbf{DUT}  & $\mathbf{84.6_{\pm 0.67}}$ & $84.1_{\pm 0.21}$ \\ 
        \textbf{ENG}  & $90.9_{\pm 0.31}$ & $\mathbf{91.1_{\pm 0.36}}$ \\
        \textbf{GER}  & $73.4_{\pm 0.15}$ & $\mathbf{73.8_{\pm 0.39}}$ \\
        \textbf{SPA}  & $81.9_{\pm 0.86}$ & $\mathbf{82.6_{\pm 0.31}}$ \\
        \textbf{W16}  & $\mathbf{47.4_{\pm 0.14}}$ & $45.4_{\pm 0.57}$ \\
        \textbf{W17}  & $46.5_{\pm 2.27}$ & $\mathbf{48.1_{\pm 2.01}}$ \\
        \textbf{Avg.} & $70.8$ & $\mathbf{70.9}$ \\
        \bottomrule
    \end{tabular}
    \caption{Results of fine-tuning pre-trained BERT-like models using the refinement technique on NER tasks.
    Refinement optimized refers to the best setup selected via grid search for each dataset.}
    \label{tab:ner_bert}
\end{table}

We evaluate the benefits of prediction refinement on a pre-trained BERT-like model.
We select two models: \texttt{bert-base-multilingual-cased}\footnote{\url{https://huggingface.co/google-bert/bert-base-multilingual-cased}} \citep{devlin2019bert} and \texttt{ModernBERT-base}\footnote{\url{https://huggingface.co/answerdotai/ModernBERT-base}} \citep{modernbert}.

These models were pre-trained without prediction refinement.
Introducing task-specific drift states during fine-tuning may disrupt pre-trained representations, particularly in early layers that encode surface and syntactic features \citep{jawahar2019bertlanguagestructure}.
To limit this perturbation, we inject refinement only into the last two attention layers, with predictions from the last three layers.

We compare a simple unigram model to the refinement model on the NER tasks in Table~\ref{tab:ner_bert}. Fine-tuning hyperparameters are given in Appendix~\ref{app:training_hyperparam}.
Refinement optimized yields small gains in average test F1 for both encoders, but improvements are not consistent across datasets.

\section{Other Training Hyperparameters} \label{app:training_hyperparam}

All experiments were run on a single V100-32GB Nvidia GPU for up to 4h for the longest experiment.
In all experiments, the best model checkpoint is selected according to the dev set score and the dev set is evaluated twice per epoch.
We use AdamW with a cosine one-cycle learning-rate schedule. The learning rate increases to its peak over the first 5\% of training updates and then decreases by cosine annealing.

\paragraph{Training from scratch.}
We train our models from scratch for 80 epochs with a batch size of 256, a peak learning rate of $3 \times 10^{-4}$, and weight decay of 0.01.
Our model has 8 layers with 8 attention heads each with a hidden dimension of 768.

\paragraph{Input representations.}
Each input element is represented by the sum of a learned $h$-dimensional lookup embedding and an $h$-dimensional byte-based representation.
Input elements are words for POS and NER, and characters for joint segmentation-POS tagging.
We encode each element as its UTF-8 byte sequence, using a learned table of 256 byte embeddings of dimension $h/4$.
A width-3 one-dimensional convolution with $h$ output channels, followed by max pooling over byte positions, produces the byte-based representation.
Dropout is applied to the byte embeddings before convolution and to the summed representation.
The lookup vocabulary is constructed from training data, with a dedicated unknown symbol for unseen elements.
For POS-to-NER transfer, we retain the source POS vocabulary.

\paragraph{BERT-like models.}
We fine-tune each model for 20 epochs using learning rates of $5 \times 10^{-5}$ and $7 \times 10^{-5}$ for \texttt{bert-base-multilingual-cased} and for \texttt{ModernBERT-base}, respectively, and 0.01 weight decay.
We run the experiments with three different random seeds and as before, we report the average test score.

\section{Dataset Subsampling}
\label{app:subsampling}

Unrestricted random sampling can leave rare tags underrepresented, so we use a greedy selection algorithm that prioritizes them, as propose by \citet{yang2020simplefewshot}.
Each tag receives a threshold based on its sentence-level presence frequency and the nominal subset size $M$.
Starting with the rarest tag, we randomly select unused sentences containing it until its accumulated occurrence count reaches the threshold or candidates are exhausted, then proceed to the next-rarest tag.
Each selected sentence updates counts for all its tag occurrences, potentially satisfying other tags before their turn.
The final subset size need not equal $M$.
Algorithm~\ref{alg:subsampling} details this process.

\begin{algorithm}[!ht]
    \caption{Dataset Sub-sampling}
    \label{alg:subsampling}
    \KwData{$\mathcal X \times \mathcal Y = \{(\vx^{(i)}, \vy^{(i)})\}_{i \in [N]}$ input dataset of size $N$, nominal target size $M$.}
    \KwResult{Subset $S \subset \{(\vx^{(i)}, \vy^{(i)})\}_{i \in [N]}$.}

    $\vf \gets \langle |\{\vy \in \mathcal Y : t \in \vy\}| / N \rangle_{t \in T}$ \tcp*{proportion of examples containing each tag}

    $\vd \gets \langle \lfloor \evf_t M \rfloor + 1 \rangle_{t \in T}$ \tcp*{per-tag thresholds derived from sentence-level presence}

    $\vc \gets \langle 0 \rangle_{t \in T}$ \tcp*{accumulated tag-occurrence counts}

    $S \gets \{\}$\;

    \For{$t \in T$ in increasing order of $\evf_t$}{
        \While{$\evc_t < \evd_t$ and an unselected example containing $t$ exists}{
            Sample $(\vx, \vy) \in \mathcal X \times \mathcal Y$ s.t.\ $t \in \vy$ and $(\vx, \vy) \notin S$\;

            $S \gets S \cup \{(\vx, \vy)\}$\;

            Update $\evc_{t'} \gets \evc_{t'} + |\{j \in [|\vy|] : y_j = t'\}|, \forall t' \in T$ \tcp*{count every tag occurrence in $\vy$}
        }
    }

    \Return $S$\;
\end{algorithm}

\end{document}